\pdfoutput=1

\documentclass[10pt,twocolumn,letterpaper]{article}

\usepackage[pagenumbers]{cvpr}

\AtBeginDocument{\raggedbottom}

\usepackage{tabularx}
\usepackage{listings}
\usepackage{pifont}
\usepackage{colortbl}
\definecolor{checkgreen}{HTML}{2A9D58}
\definecolor{crossred}{HTML}{C8524A}
\definecolor{oursteal}{HTML}{1A9C9C}

\newcommand{\method}{WorldRender}

\AtBeginDocument{%
  \crefname{figure}{Figure}{Figures}%
  \Crefname{figure}{Figure}{Figures}%
  \crefname{table}{Table}{Tables}%
  \Crefname{table}{Table}{Tables}%
  \crefname{section}{Section}{Sections}%
  \Crefname{section}{Section}{Sections}%
  \crefname{equation}{Equation}{Equations}%
  \Crefname{equation}{Equation}{Equations}%
}
\newcommand{\reff}[1]{\Cref{#1}}
\newcommand{\reft}[1]{\Cref{#1}}
\newcommand{\refs}[1]{\Cref{#1}}
\newcommand{\refeq}[1]{\Cref{#1}}
\newcommand{\refsupp}[1]{Supplementary Section~\ref{#1}}

\definecolor{cvprblue}{rgb}{0.21,0.49,0.74}
\usepackage[pagebackref,breaklinks,colorlinks,allcolors=cvprblue]{hyperref}

\def\confName{CVPR}
\def\confYear{2027}

\title{\method: A Multi-Modal and Multi-Fidelity Dataset for Proxy-Conditioned World Modeling}

\author{%
Chaofan Luo$^{1*}$\quad Zihao Yang$^{2*}$\quad Wangbo Yu$^{1\dagger}$\quad Wenbo Hu$^{1\ddagger}$\quad Xiao-Lei Li$^3$\\
Yiran Wang$^1$\quad Zhihang Zhong$^4$\quad Shaofeng Zhang$^{2\dagger}$\quad Ying Shan$^1$\quad Yanyong Zhang$^2$\\[4pt]
{\small $^1$ARC Lab, Tencent IEG\quad $^2$Independent Researcher\quad $^3$Tsinghua University}\\
{\small $^4$Shanghai Jiao Tong University}\\[3pt]
{\small $^*$Equal contribution\quad $^\dagger$Corresponding authors\quad $^\ddagger$Project lead}\\[3pt]
{\small \url{https://luocfprime.github.io/WorldRender/}}
}

\makeatletter
\patchcmd{\@maketitle}{\vspace*{24pt}}{\vspace*{20pt}}{}%
  {\PackageError{main}{Could not adjust title-to-author spacing}{}}
\patchcmd{\@maketitle}{\vspace*{12pt}}{\vspace*{0pt}}{}%
  {\PackageError{main}{Could not adjust title spacing}{}}
\apptocmd{\@maketitle}{%
  \begin{minipage}{\textwidth}
    \centering
    \includegraphics[width=\linewidth]{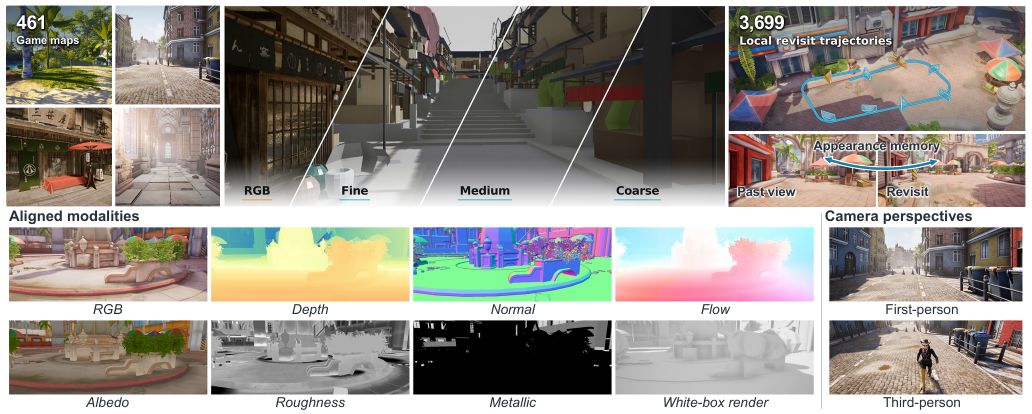}
    \captionof{figure}{\textbf{\method{} overview.}
      461 game maps with pixel-aligned RGB, white-box renders of fine, medium, and coarse proxies, depth, normals, optical flow, and material buffers, in first- and third-person views.
      3,699 local revisit trajectories return to previously observed locations for appearance memory.}
    \label{fig:teaser}
  \end{minipage}\par
  \vspace{16pt}%
}{}{\PackageError{main}{Could not insert the teaser below the title}{}}
\makeatother

\begin{document}
\maketitle
\begingroup
\begin{abstract}
Recent advances in LLM-based 3D modeling have made it possible to pair agent-built coarse proxies with video diffusion renderers, enabling a hybrid generation paradigm for interactive video world models.
Scaling this paradigm requires models to handle diverse proxy types and varying levels of detail while maintaining consistent appearance across long trajectories and repeated visits.
However, existing datasets are limited in scale and cover a narrow range of proxy fidelities and modalities, with short trajectories that lack sufficient loop closures for learning long-term consistency.
To address these limitations, we introduce \method{}, a comprehensive dataset for proxy-conditioned world modeling.
It pairs RGB videos with colored and white-box proxies at three levels of detail, covering diverse local revisits and long traversals in both first- and third-person views.
Each sequence also includes aligned ground-truth depth, normals, optical flow, and material buffers.
To improve long-horizon consistency, we also develop a geometry-guided memory mechanism that retrieves complementary historical views as references for subsequent generation.
Trained on \method{}, the resulting model produces high-quality videos and surpasses state-of-the-art closed-source models in revisit consistency.
Finally, we introduce a benchmark to evaluate appearance memory across scenes and revisit intervals, enabling systematic comparisons of how well models retain generated content under proxy control.
\end{abstract}
\par
\endgroup

\begingroup
\section{Introduction}
\label{sec:introduction}
\begingroup
Recent advances in LLMs have enabled agents to create 3D scenes and videos through modeling tools~\cite{openai2026astra,anthropic2026fable52}, yet producing photorealistic rendered videos remains time-consuming and costly~\cite{zhan2026magpie,gomeznogales2026coarse}.
Proxy-conditioned video world models offer a hybrid paradigm that uses video diffusion to synthesize fine geometric details and realistic appearances from coarse scene proxies~\cite{liang2026codevideomodel,gomeznogales2026coarse,fang2026solarrenderer}, generating geometrically controlled, interactive, and explorable worlds~\cite{chen2026codeworld,chi2026agentgarten,lu2026streamrender,zhan2026magpie,zhang2026matrixgame4,li2026cocodeworld}.
Although these models generate plausible videos, they still struggle to recover earlier appearance when revisiting locations after extended exploration~\cite{zhan2026magpie,fang2026solarrenderer}, and generalization beyond narrow scene domains remains unestablished for some approaches~\cite{lu2026streamrender,liao2026streamingcwm}.
Training for both visual quality and persistent memory requires diverse RGB sequences paired with the proxy formats and fidelity levels used by different models~\cite{chen2026codeworld,zhan2026magpie,liang2025diffusionrenderer,fang2026solarrenderer}, together with extended trajectories that deliberately revisit earlier content.
Existing paired datasets cover limited combinations of scenes and proxy fidelities~\cite{zhan2026magpie,mogoai2026magpielite,xu2026worldrover,alayalab2026worldroverstyles,gomeznogales2026coarse}.
Dedicated revisit datasets provide memory supervision but lack paired multi-fidelity proxies~\cite{yu2025contextmemory,ye2026mind,xiang2026viewrope}.
Few datasets provide both diverse proxy conditions and sustained revisits, which limits joint large-scale training of proxy-conditioned visual synthesis and persistent memory.
\par
\endgroup

\begingroup
We introduce \method{}, the largest open-source synthetic rendering dataset to date for proxy-conditioned world modeling with 461 scenes.
Each scene pairs ground-truth RGB videos with aligned colored and white-box proxies at fine, medium, and coarse levels of detail.
To construct these proxies, we develop an agentic modeling pipeline that progressively abstracts scene assets by identifying which semantic parts to retain, merge, or remove.
This approach preserves object identity and structural integrity more faithfully than existing primitive abstraction methods~\cite{fedele2025superdec,ye2025primitiveanything} (\reff{fig:proxy-comparison}), producing high-quality RGB-proxy pairs across fidelity levels.
An agentic trajectory planner then adapts to each scene's layout to create routes with varying lengths and revisit frequencies, combined with both first- and third-person perspectives, providing diverse sequences for learning memory over different exploration horizons.
Alongside these pairs, we provide synchronized depth, surface normals, optical flow, and material buffers including albedo, roughness, and metallic.
These aligned modalities support individual or combined proxy conditions for world modeling, while also providing supervision for geometry estimation and texture generation~\cite{liang2025diffusionrenderer,zeng2026rgbxnext,chen2023text2tex}.
\par
\endgroup

\begingroup
To maintain consistency throughout long-horizon exploration, we further develop a geometry-guided memory mechanism tailored to proxy-conditioned video world models.
Our \emph{memory tracing} uses rendered proxy depth to trace target-visible surfaces back to historical cameras and select complementary references through occlusion-aware visibility tests.
This target-to-history formulation avoids the sampling errors of sparse forward projection~\cite{shen2026lyra,joo2026covrag}, which affects covisibility estimates and lead to ranking errors of candidate references.
Since proxy depth is rendered, memory tracing also requires no depth estimation on generated frames, which saves its cost and prevents its errors from accumulating over long trajectories.
We feed the retrieved history frames into the diffusion model's self-attention as context for subsequent generation.
Using this mechanism, we train a proxy-conditioned video world model on \method{} for long-horizon generation with persistent appearance memory.
It produces high-quality videos and outperforms both commercial and open-source models in long-horizon revisit consistency.
\par
\endgroup

\begingroup
To evaluate long-horizon consistency under proxy control, we introduce a benchmark for proxy-conditioned video world models.
It covers held-out scenes and diverse trajectories that include revisits at short, medium, and long intervals.
The protocol combines pixel-level evaluation of same-pose revisits with geometry-aware appearance comparisons across viewpoints, allowing memory to be assessed under parallax and image misalignment.
\par
\endgroup

Our contributions are:
\begingroup
\begin{itemize}
  \item {We introduce \method{}, the largest open-source synthetic rendering dataset to date for proxy-conditioned world modeling, pairing RGB videos with colored and white-box proxies at three fidelity levels, aligned auxiliary modalities, and diverse revisit trajectories in first- and third-person views.}
  \item {We design a geometry-guided memory mechanism for proxy-conditioned video world models, supporting long-horizon appearance consistency throughout exploration and repeated visits.}
  \item {We establish a comprehensive benchmark for evaluating consistency in proxy-conditioned video world models across diverse revisit intervals, including same-pose and cross-view revisits.}
\end{itemize}
\endgroup
\par
\endgroup

\begin{table*}[t]
  \centering
  \small
  \caption{\textbf{Comparison with public datasets.}
    Each modality paired with the target RGB can serve as a proxy condition.}
  \label{tab:dataset-comparison}
  \vspace{-6pt}
  \renewcommand{\arraystretch}{1.10}
  \newcommand{\yes}{\textcolor{checkgreen}{\ding{51}}}
  \newcommand{\yyes}{\textcolor{checkgreen}{\ding{51}\kern-0.15em\ding{51}}}
  \newcommand{\no}{\textcolor{crossred!75}{\ding{55}}}
  \newcommand{\nr}{\textcolor{gray}{NR}}
  \newcommand{\viewpair}[2]{#1\,/\,#2}
  \newcommand{\tabbody}{%
    \toprule
    & & & & & \multicolumn{6}{c}{\textbf{Proxy modalities}} & & \\
    \cmidrule(lr){6-11}
    \textbf{Dataset} & \textbf{Scenes} & \textbf{Res.} & \textbf{View (F/T)} & \textbf{Chars.}
      & \textbf{WB} & \textbf{D} & \textbf{N} & \textbf{F} & \textbf{M} & \textbf{S}
      & \textbf{Revisit} & \textbf{Text} \\
    \midrule
    \multicolumn{13}{l}{\textit{World Model Memory}} \\
    MIND~\cite{ye2026mind} & 40+ & \textbf{1080p} & \viewpair{\yes}{\yes} & \nr
      & \no & \no & \no & \no & \no & \no & \yes & Short \\
    Context as Memory~\cite{yu2025contextmemory} & 12 & \nr & \viewpair{\no}{\no} & \nr
      & \no & \no & \no & \no & \no & \no & \yes & Short \\
    \midrule
    \multicolumn{13}{l}{\textit{Proxy-Paired Rendering}} \\
    Magpie Lite~\cite{zhan2026magpie} & 20 & \textbf{1080p} & \nr & \nr
      & \yes & \no & \no & \no & \no & \no & \yes & \nr \\
    WorldRover~\cite{xu2026worldrover} & 6 & 720p & \viewpair{\yes}{\yes} & 70+
      & \yes\textsuperscript{a} & \yes & \no & \yes & \no & \no & \no & \nr \\
    SolarRenderer~\cite{fang2026solarrenderer} & \nr & 1344$\times$768 & \viewpair{\yes}{\yes} & \nr
      & \yes\textsuperscript{b} & \no & \no & \no & \no & \yes\textsuperscript{c} & \no & \textbf{Structured} \\
    \midrule
    \rowcolor{oursteal!10}
    \textbf{\method{} (Ours)} & \textbf{461} & \textbf{1080p} & \viewpair{\yes}{\yes} & \textbf{205}
      & \yyes & \yes & \yes & \yes & \yes & \no & \yes & \textbf{Structured} \\
    \bottomrule%
  }
  \sbox0{\setlength{\tabcolsep}{0pt}\begin{tabular}{lrccrcccccccl}\tabbody\end{tabular}}%
  \setlength{\tabcolsep}{\dimexpr(\textwidth-\wd0)/26\relax}%
  \sbox0{\begin{tabular}{lrccrcccccccl}\tabbody\end{tabular}}%
  \addtolength{\tabcolsep}{\dimexpr(\textwidth-\wd0)/26\relax}%
  \begin{tabular}{lrccrcccccccl}\tabbody\end{tabular}

  \vspace{1pt}
  \begin{minipage}{\textwidth}
    \footnotesize
    Our scene count is the number of unique map IDs.
    F/T: first-/third-person. \yes: documented; \no: not documented; \nr: not reported.
    WB: white-box RGB (\yyes: multiple detail levels); D: depth; N: normals; F: optical flow; M: material; S: segmentation masks.
    Revisit: a dedicated protocol for returning to previously observed locations.
    Text: Short, free-form descriptions; Structured, field- or tag-based annotations.
    \textsuperscript{a}White-shaded renders preserve the original scene geometry and fine details, without previs abstraction.
    \textsuperscript{b}WB pairs come from Blender renders (not publicly released) and the public Magpie Lite dataset.
    \textsuperscript{c}Semantic segmentation for CARLA; object masks for UnrealZoo.
  \end{minipage}
  \vspace{-5pt}
\end{table*}

\begingroup
\section{Related Work}
\label{sec:related_work}

\begingroup
\paragraph{Proxy-conditioned generative rendering.}
LLM agents build editable 3D scenes through tools such as Blender and Unreal Engine~\cite{openai2026astra,anthropic2026fable52,hu2024scenecraft,lu2025ll3m,tang2025unrealllm}.
These editable scenes can guide video generation~\cite{wan2025wan,kong2024hunyuanvideo}, forming a hybrid rendering paradigm in which diffusion models synthesize detailed appearance from reference inputs, geometric buffers, or coarse proxies~\cite{jiang2025vace,ju2025fulldit,nvidia2025cosmostransfer,liang2025diffusionrenderer,zeng2026rgbxnext,gomeznogales2026coarse,zhan2026magpie,fang2026solarrenderer,liang2026codevideomodel}.

Beyond generating videos from predefined routes and scripts, video world models support exploration in response to user actions~\cite{parkerholder2025genie3,sun2025worldplay}.
Here, proxy-conditioned approaches use code or game engines to maintain world state and guide successive observations, enabling continuous interaction within programmable environments~\cite{chen2026codeworld,huang2026programmable,fang2026coder,chi2026agentgarten,zhan2026magpie,lu2026streamrender,zhang2026matrixgame4,li2026cocodeworld,nvidia2026interactivecosmos}.

To support training proxy-conditioned world models, existing datasets each cover only part of the required supervision.
Simulation datasets and environments provide scenes, camera trajectories, and geometric annotations~\cite{zhong2025unrealzoo,wang2020tartanair,patel2025tartanground,fonder2019midair,kastingschafer2025seed4d,li2023matrixcity,xu2026worldrover,alayalab2026worldroverstyles}, while paired rendering datasets match target videos with synthetic or video-derived conditions~\cite{gomeznogales2026coarse,gomeznogales2026pairfree,xu2026proxy2world,mogoai2026magpielite,huang2026generative,fang2026solarrenderer,wang2026building}.
Complementing these structural signals, memory datasets organize long sequences around revisits to support recovery of previously observed appearance~\cite{yu2025contextmemory,ye2026mind,xiang2026viewrope}.
Learning appearance under different levels of geometric detail further calls for multiple abstractions of the same scene.
\method{} integrates multi-fidelity colored and white-box proxies, aligned auxiliary modalities, and diverse revisit trajectories.
\par
\endgroup

\begingroup
\vspace{-5pt}
\paragraph{Memory in video world models.}
While proxies prescribe current-view structure, consistent revisits require access to visual history \emph{beyond the recent context}~\cite{king2026echomemory}.
Existing methods retain or retrieve visual observations and attention features~\cite{xiao2025worldmem,yu2025contextmemory,wang2026matrixgame,sun2025worldplay,zhang2025framepack,oshima2025worldpack,hong2025relic,cai2025mixturecontexts,wu2026worldtrace,chen2026reworld,chen2025vrag,yang2026decmem,guo2026memorize,yang2026gear,xu2026glimpse,dou2026slotmemory,wang2026redate,li2025vmem,huang2025memory,gao2026memcam,joo2026covrag,seo2026seoulworld,fu2026plenoptic,peng2026car}, construct spatially aligned memories~\cite{yu2024viewcrafter,ren2025gen3c,wu2025spatialmemory,zhao2025spatia,yin2026evoke,wang2026anchorweave,li2026i3dm,yu2026mosaicmem,xu2026ucm,huang2025voyager,chen2025deepverse,zhang2026worldstereo,wang2026latentspatialmemory,zhang2026fourlc,he2026ppmem,choi2026l3gworld,fang2026agiworld,lv2026octworld,wang2026evoworld,wan2026totem}, or encode history in learned scene representations and recurrent states~\cite{savov2025statespacediffuser,yu2025videossm,wu2026infiniteworld,chen2026out,li2026walkingimplicit,garcin2026persist,hu2026learningretrieve,shi2026honeycomb,wu2026worldt3,po2025longcontext,wu2025pack,lillemark2026flowequivariant,xia2026loci,yu2025malt,chen2026rad,li2026arl2,bian2026echoinfinity,lee2025edeline,zhu2025memorizegenerate,zhang2026tinyhistory,yu2026memlearner,wu2026geometryforcing,huang2026cinescene,wei2026gimworld}.
For geometric retrieval, camera-frustum overlap does not resolve occlusion, while retrieval from reconstructed surfaces depends on depth estimates that can be unreliable on generated frames~\cite{yu2025contextmemory,li2025vmem,wang2026anchorweave,shen2026lyra,xu2026glimpse}.
In proxy-conditioned generation, rendered proxy depth is available for historical and upcoming views, eliminating depth estimation from generated frames.
Our memory tracing (\refs{sec:method}) uses this geometry to trace target surfaces back to historical cameras, test visibility, and select complementary references covering content absent from the current context.
\method{} supplies the revisit trajectories, proxies, and cameras needed for this retrieval, and its benchmark tests whether models remember surfaces after they leave the view.
Surfaces already visible in the input frame are carefully excluded to avoid leakage.
\par
\endgroup
\endgroup

\vspace{-1pt}
\section{The \method{} Dataset}
\label{sec:dataset}

\begin{figure*}[t]
  \centering
  \includegraphics[width=\linewidth,trim=5bp 0bp 5bp 0bp,clip]{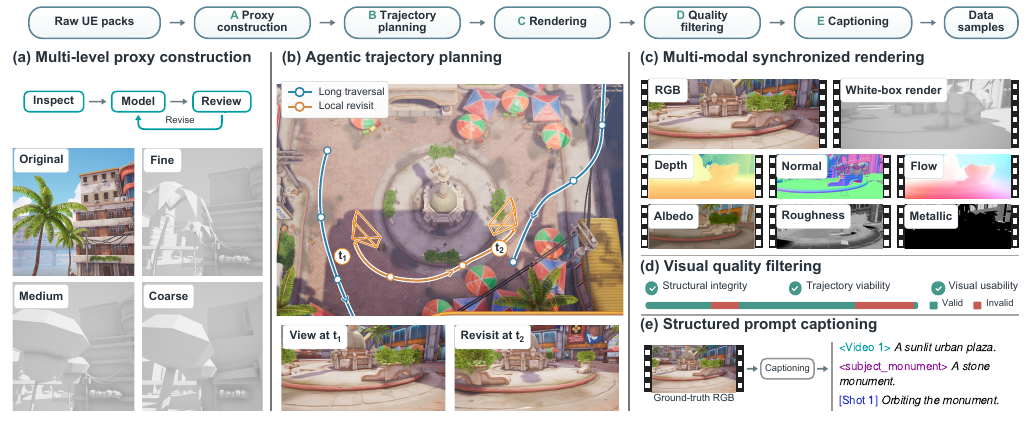}
  \caption{\textbf{\method{} data engine.}
    Agents build multi-level proxies and plan revisit trajectories in Unreal Engine maps.
    Each recorded path is replayed in the original scene and the proxies to render aligned modalities, which are then filtered and captioned.}
  \label{fig:data-pipeline}
\end{figure*}

\subsection{\method{} Data Engine}

Our goal is to construct a dataset that supports two capabilities of world models: \textbf{proxy-conditioned rendering} and \textbf{memory training}.
Proxy-conditioned rendering requires each video to be paired with a \textit{previs proxy} that is \emph{faithful} to the scene's geometry and layout, yet \emph{abstract} enough for the model to generate the appearance.
Memory training requires trajectories that return to previously observed locations, because only then does consistency with the past constrain what the model should generate.

In the following content, we first outline the data engine and then detail its two core designs, multi-level proxy construction and trajectory planning, which are central to achieving these goals.

\paragraph{Pipeline overview.}

Our \method{} data engine (\reff{fig:data-pipeline}) produces training samples from Unreal Engine maps in five stages.
First, a modeling agent builds multi-level proxies for every asset and assembles them into proxy maps using the original instance transforms.
In parallel, a trajectory planning agent plans local revisits and long traversals from the map layout and landmarks, and an in-engine character then executes them in the original scene to record camera paths.
Each recorded path is then replayed in the original scene and in every proxy map to render aligned RGB, white-box videos, and G-buffer channels.
Next, a quality filtering stage removes frame intervals with heavy occlusion, irregular wall contact, or cross-modal misalignment, all of which would compromise the quality of the dataset.
Finally, a captioning agent writes high-quality structured prompts for the remaining clips.
Built on an agentic harness, the data engine adapts flexibly to heterogeneous maps and asset packs while keeping the orchestration of large-scale production uniform.
\refsupp{supp:data-engine} describes this process in detail.

\begin{figure}[t]
  \centering
  \includegraphics[width=\linewidth]{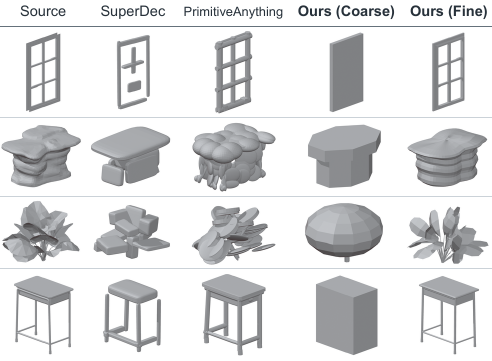}
  \caption{\textbf{Proxy construction methods.}
    SuperDec~\cite{fedele2025superdec} and PrimitiveAnything~\cite{ye2025primitiveanything} thicken or detach thin parts and fragment organic shapes.
    Our coarse proxy keeps each asset's dominant volume, and our fine proxy keeps its thin structural parts.}
  \label{fig:proxy-comparison}
\end{figure}

\paragraph{Agentic multi-level proxy construction.}
A \emph{previs proxy} is fundamentally a representation of semantics and scene layout: it conveys what each object is and how it shapes the scene, while abstracting away detailed appearance for the model to generate.
Primitive abstraction methods~\cite{fedele2025superdec,ye2025primitiveanything} aim to represent a shape with a compact set of simple primitives.
However, they fit these primitives to surface geometry only and neglect the semantics of each instance, so they misjudge which parts matter (\reff{fig:proxy-comparison}).
Thin structures that define an object, such as window frames and desk legs, are thickened, merged, or detached, while organic shapes such as foliage break into many overlapping primitives.

We instead take an agentic approach that abstracts each object to different levels of detail while preserving its semantics and coarse shape.
For each asset, a modeling agent first inspects the source geometry, size, materials, and reference views.
It then decides which semantic parts to keep, merge, or remove, and writes Blender code that assembles the retained parts from simple primitives such as boxes, cylinders, extrusions, and revolutions.
Since the generated code can still misplace or distort parts, we wrap modeling in an agentic loop.
The agent reviews each result by assembling the proxies back into the scene and observing them from key views, and proxies that do not match the original structure are revised in the next iteration.

A single level of abstraction would tie the model to one conditioning strength, whereas previs inputs vary in fidelity.
We therefore build three levels of detail with progressive abstraction:
\emph{fine} proxies keep the main silhouette, major openings, supports, and occluders;
\emph{medium} proxies keep the main volumes and large openings, but merge small openings and repeated details;
\emph{coarse} proxies reduce each asset to a few simple volumes and keep only the openings that a person can pass through.
Each level is built independently from the source asset, so errors do not propagate across levels.
Training across levels exposes the model to a range of conditioning strengths, and the level of detail controls the trade-off between control and generative freedom.
Each proxy is also produced in two appearance variants.
The \emph{white-box} variant uses uniform white materials, whereas the \emph{colored} variant assigns each part a flat color derived from its source materials but with no texture or lighting.
Finally, every proxy mesh is placed with the original instance transforms, so all levels stay pixel-aligned with the original scene without a separate registration step.

\vspace{4pt}
\paragraph{Agentic trajectory planning.}
To learn to use memory, a world model must see trajectories that revisit previously observed views and landmarks.
Random trajectories, such as splines through randomly sampled points~\cite{yu2025contextmemory} or walks toward random goals on a navigation mesh~\cite{xu2026worldrover}, return to earlier content only by chance.
Template-based trajectories~\cite{lu2026orbia,sun2025worldplay} repeat a few fixed motion patterns whose shapes are not adapted to the map, which increases the risk of passing through walls or blocked by occluders.
Short templates also cover little of a large scene, which limits their value for training long-horizon world models.

\begin{figure}[t]
  \centering
  \includegraphics[width=\linewidth]{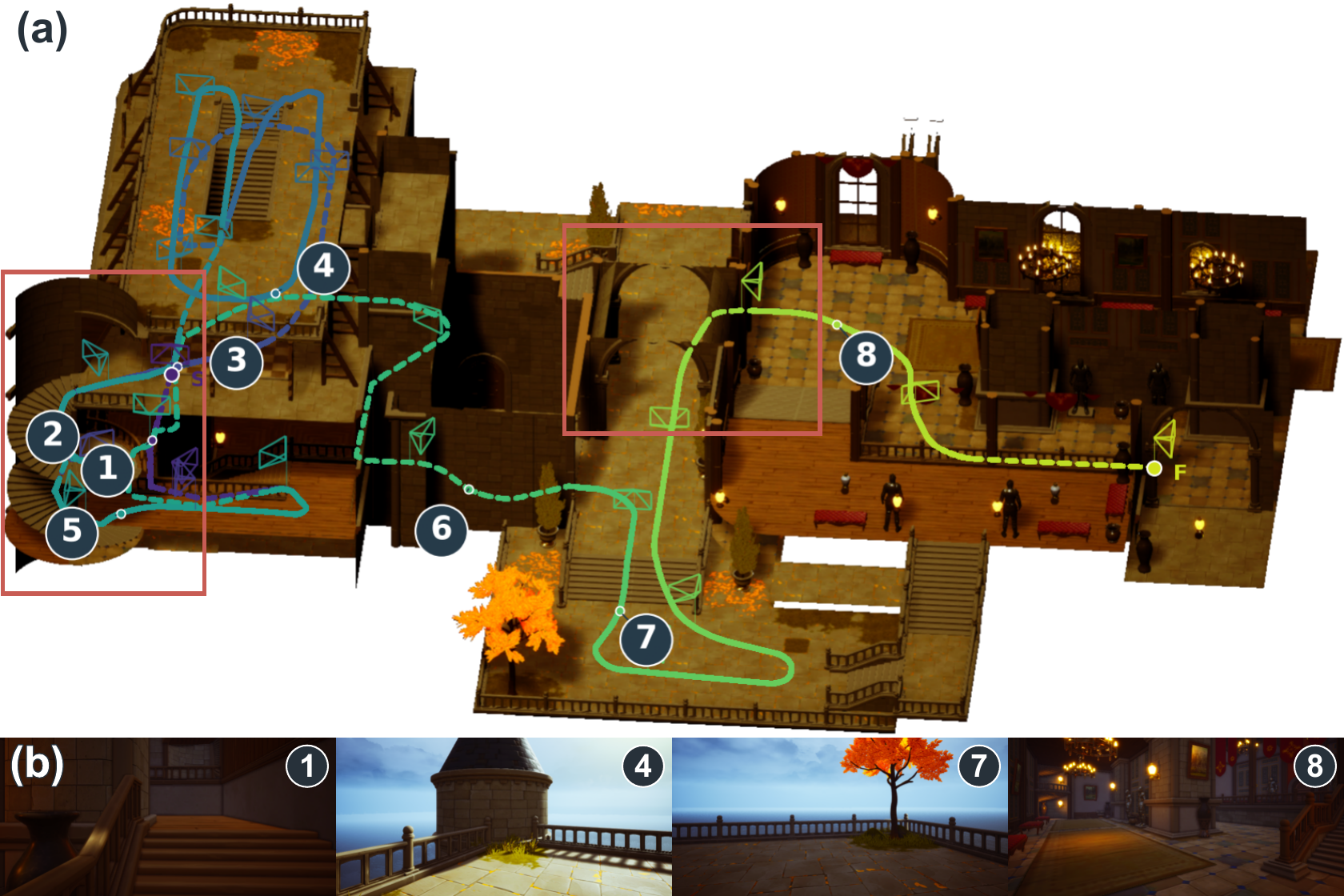}
  \caption{\textbf{Agentic trajectory planning across complex terrain.}
    Our agent plans and executes a long traversal that climbs a spiral staircase and passes through doorways and stepped passages (red boxes), connecting indoor halls, a roof terrace, and an outdoor courtyard in a continuous walk.
    (a) Recorded trajectory, colored by time; dashed segments indicate occlusion.
    (b) Captured views along the route.}
  \label{fig:agentic-trajectory}
  \vspace{4pt}
\end{figure}

\vspace{6pt}
We instead plan two complementary types of trajectories.
\emph{Local revisits} are organized around one to three recognizable landmarks and return to them after an interval from a different viewpoint.
\emph{Long traversals} cross regions through different landmarks and connections, and often return to earlier areas along alternative routes (\reff{fig:agentic-trajectory}).

\vspace{6pt}
To achieve this, the planning agent first drafts a coarse plan for each trajectory based on map regions and landmarks, specifying its starting point, approximate duration, and the landmarks to visit.
A coding agent then implements the plan as a compact program.
The program composes control points on the map with gaze directives, such as facing a landmark.
The agent refines control points around stair turns and landings and aligns passage approaches with the openings.
This turns trajectory planning into a coding problem: the coding agent can preview a route, check that every segment lies on the navigable surface, and edit the program before recording.

\subsection{Statistics and Details}

\begin{figure}[t]
  \centering
  \includegraphics[width=\linewidth]{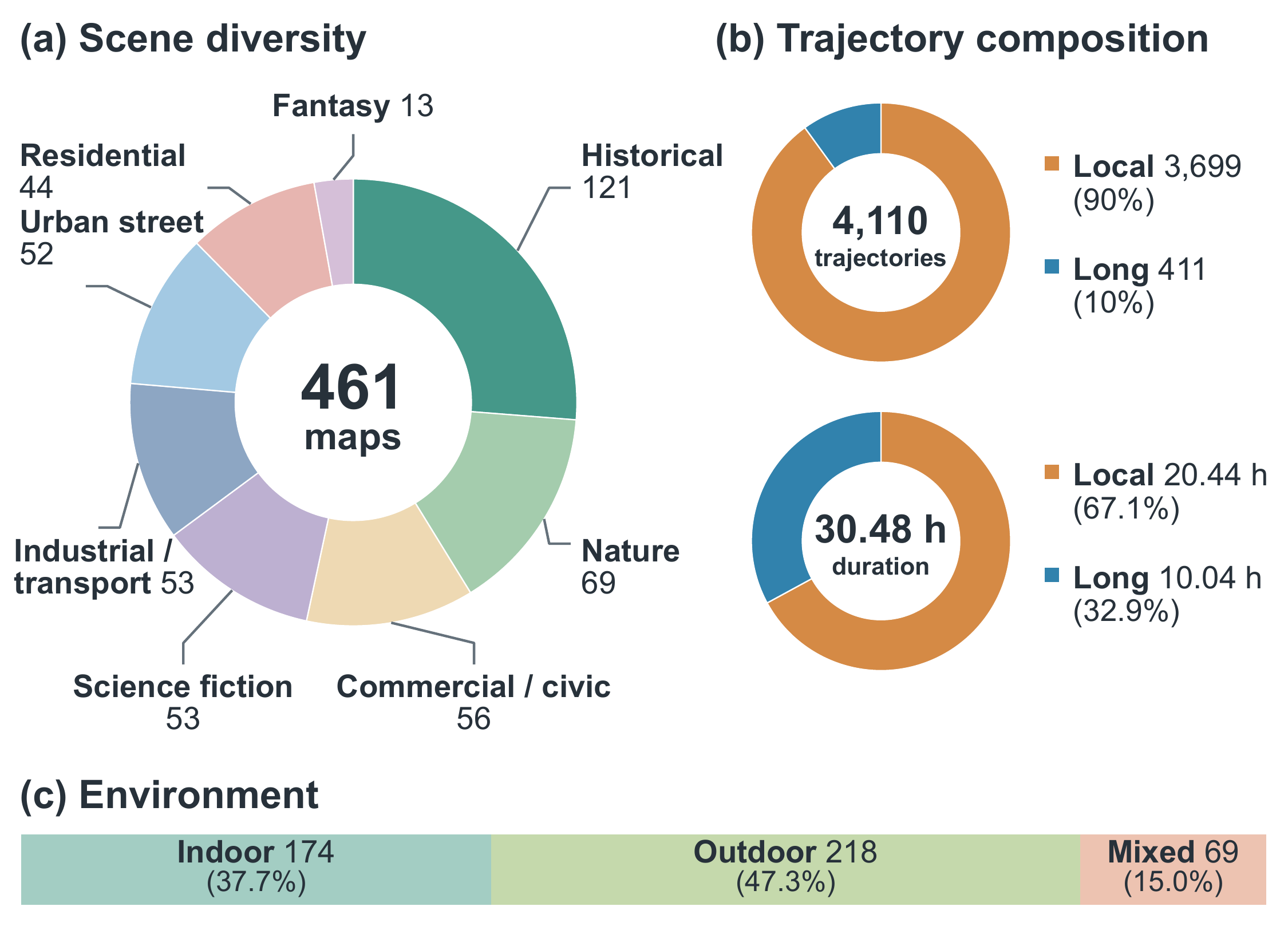}
  \caption{\textbf{\method{} dataset statistics.}
    (a) Scene categories across 461 maps.
    (b) Local revisits and long traversals contribute 4,110 trajectories and 30.48 hours of retained footage.
    (c) Environment distribution over the same maps.
    Scene categories and environment labels are annotated by a VLM.}
  \label{fig:dataset-statistics}
\end{figure}

\reff{fig:teaser} shows the modalities, proxy levels, and revisit trajectories in \method{}, and \reft{tab:dataset-comparison} compares it with public datasets for world model memory and proxy-paired rendering.
MIND~\cite{ye2026mind} and Context as Memory~\cite{yu2025contextmemory} provide no proxies, WorldRover~\cite{xu2026worldrover} renders the original detailed assets in white without abstraction, and Magpie Lite~\cite{zhan2026magpie} offers coarse white-box scenes of limited variety with frequent misalignment to the RGB.
\method{} is the only one that pairs revisit trajectories with white-box proxies at multiple levels of detail.

We manually rate each map on a 1--5 scale and discard maps scored 2 or lower.
After filtering, \method{} contains diverse 4,110 trajectories across 461 maps, totaling 30.48 hours of captioned clips.
The maps span eight semantic categories and indoor, outdoor, and mixed environments (\reff{fig:dataset-statistics}).

Although long traversals make up only 10\% of trajectories, they provide 32.9\% of the footage, complementing short local revisits with longer paths across scene regions.

\section{Method}
\label{sec:method}
\begingroup

The proxy provides scene geometry and camera motion that we use to recover previously generated appearance during revisits.
Our mechanism has two stages (\reff{fig:memory-mechanism}): \emph{memory tracing} retrieves complementary historical views, and \emph{memory as references} conditions subsequent generation on the retrieved appearance.

\begin{figure}[t]
  \centering
  \includegraphics[width=\linewidth]{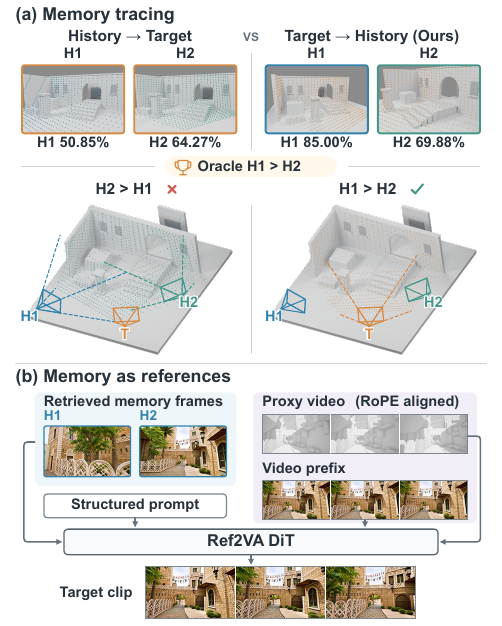}
  \caption{\textbf{Memory tracing and memory as references.}
    (a) In a constructed proxy scene, sparse history-to-target projection without
    splatting reverses the coverage ranking; target-to-history depth tests preserve it.
    (b) Greedily selected memory keyframes and a structured prompt condition
    generation alongside the RoPE-aligned proxy video and fixed prefix.
    New keyframes are appended to memory.}
  \label{fig:memory-mechanism}
\end{figure}

\paragraph{Memory tracing.}
Existing methods typically index historical frames by camera pose when retrieving them as memory references.
They select frames whose field of view or estimated geometry overlaps the target camera~\cite{yu2025contextmemory,xiao2025worldmem,li2025vmem,wang2026anchorweave,shen2026lyra,joo2026covrag}.
However, history geometry estimated from generated frames may introduce pose and depth errors which accumulate over long trajectories~\cite{wang2026anchorweave,shen2026lyra,wei2026gimworld}.
We instead compute covisibility from rendered \emph{proxy depth}, so retrieval requires no depth estimation and remains independent of generated image quality.
Rather than projecting history geometry into the target view (history-to-target), which is the common approach~\cite{shen2026lyra,joo2026covrag}, we determine which target surfaces each historical keyframe observed and select keyframes that jointly observe as much of the target as possible (target-to-history).

Specifically, we sample target pixels on a regular grid, lift them to 3D points with proxy depth, and project them into each historical keyframe.
A point counts as observed only if it projects within the image and passes a depth-consistency test against the historical proxy depth.
Keyframes are then selected greedily, each adding the most target points not yet covered.
Starting from target-visible surfaces and testing their visibility in history accounts for occlusion in both views.
It also avoids the coverage underestimation caused by sparse history-to-target projection without splatting, which can reverse reference rankings in the constructed toy example of \reff{fig:memory-mechanism}~(a).

\begin{figure}[t]
  \centering
  \includegraphics[width=\linewidth]{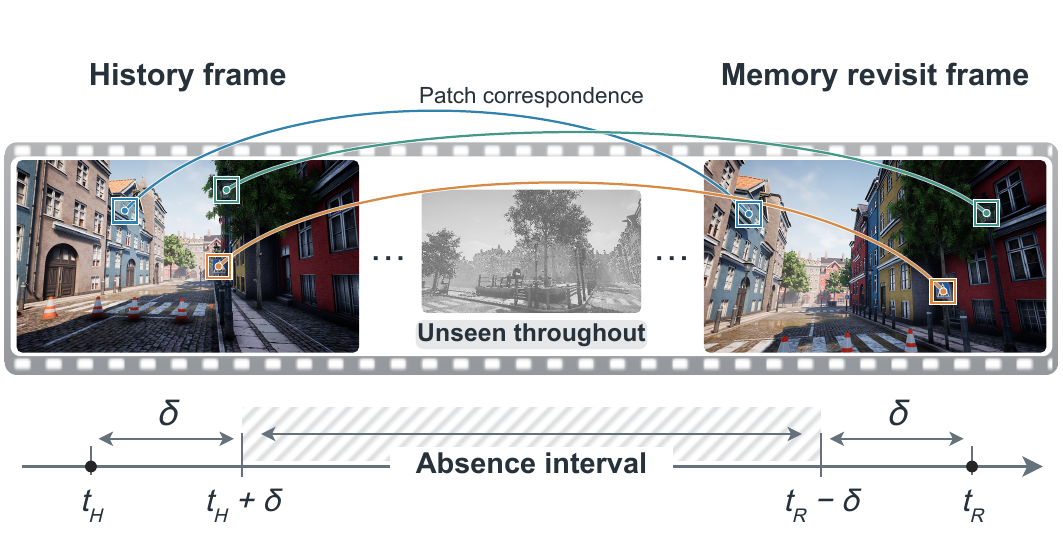}
  \caption{\textbf{Revisit events.}
    Colored links illustrate patch correspondences between the history frame $H$ and the memory revisit frame $R$.
    The matched surfaces must remain unseen throughout the absence interval $J=[t_H+\delta,t_R-\delta]$; the two transition margins are excluded.
    The gray image illustrates an intervening unseen view.}
  \label{fig:revisit-benchmark}
\end{figure}

\begingroup
\color{black}
\begin{table*}[t]
  \centering
  \small
  \caption{\textbf{Cross-view revisit results.}
    Bidirectional DINOv2 and reprojected SigLIP scores, averaged with equal weight per event, per absence-duration tier and over all 55 events.
    Bold and underline mark the best and second-best results.}
  \label{tab:cross-view}
  \renewcommand{\arraystretch}{1.10}
  \newcommand{\tabbody}{%
    \toprule
    & \multicolumn{2}{c}{\textbf{Short (29)}} & \multicolumn{2}{c}{\textbf{Middle (20)}} & \multicolumn{2}{c}{\textbf{Long (6)}} & \multicolumn{2}{c}{\textbf{All (55)}} \\
    \cmidrule(lr){2-3}\cmidrule(lr){4-5}\cmidrule(lr){6-7}\cmidrule(lr){8-9}
    \textbf{Method} & \textbf{DINOv2}$\uparrow$ & \textbf{SigLIP}$\uparrow$ & \textbf{DINOv2}$\uparrow$ & \textbf{SigLIP}$\uparrow$ & \textbf{DINOv2}$\uparrow$ & \textbf{SigLIP}$\uparrow$ & \textbf{DINOv2}$\uparrow$ & \textbf{SigLIP}$\uparrow$ \\
    \midrule
    \multicolumn{9}{l}{\textit{Commercial models}} \\
    Seedance 2.5~\cite{bytedance2026seedance25} & 0.4174 & 0.6527 & 0.3983 & 0.6444 & 0.3740 & 0.6407 & 0.4057 & 0.6483 \\
    Wan 3.0~\cite{alibaba2026wan30} & 0.3867 & 0.6549 & 0.4163 & 0.6756 & 0.3802 & \underline{0.6614} & 0.3968 & 0.6631 \\
    Kling 4.0~\cite{kuaishou2026kling40} & 0.4100 & 0.6507 & 0.4393 & 0.6507 & 0.3618 & 0.6611 & 0.4154 & 0.6518 \\
    \midrule
    \multicolumn{9}{l}{\textit{Open-source models}} \\
    MiniMax H3~\cite{minimax2026h3} & 0.3584 & 0.6450 & 0.4017 & 0.6521 & 0.3520 & 0.6483 & 0.3734 & 0.6479 \\
    SolarRenderer~\cite{fang2026solarrenderer} & 0.4954 & 0.6745 & \underline{0.5379} & \underline{0.7045} & 0.3963 & 0.6532 & \underline{0.5001} & \underline{0.6831} \\
    \midrule
    Ours w/o memory & \underline{0.4972} & \underline{0.6817} & 0.5106 & 0.6794 & \underline{0.4398} & 0.6530 & 0.4958 & 0.6778 \\
    \rowcolor{oursteal!10}
    \textbf{Ours} & \textbf{0.5963} & \textbf{0.7206} & \textbf{0.6881} & \textbf{0.7572} & \textbf{0.5455} & \textbf{0.7060} & \textbf{0.6241} & \textbf{0.7323} \\
    \bottomrule%
  }
  \sbox0{\setlength{\tabcolsep}{0pt}\begin{tabular}{lcccccccc}\tabbody\end{tabular}}%
  \setlength{\tabcolsep}{\dimexpr(\textwidth-\wd0)/18\relax}%
  \sbox0{\begin{tabular}{lcccccccc}\tabbody\end{tabular}}%
  \addtolength{\tabcolsep}{\dimexpr(\textwidth-\wd0)/18\relax}%
  \begin{tabular}{lcccccccc}\tabbody\end{tabular}
\end{table*}

\begin{figure*}[t]
  \vspace{6pt}
  \centering
  \includegraphics[width=\linewidth]{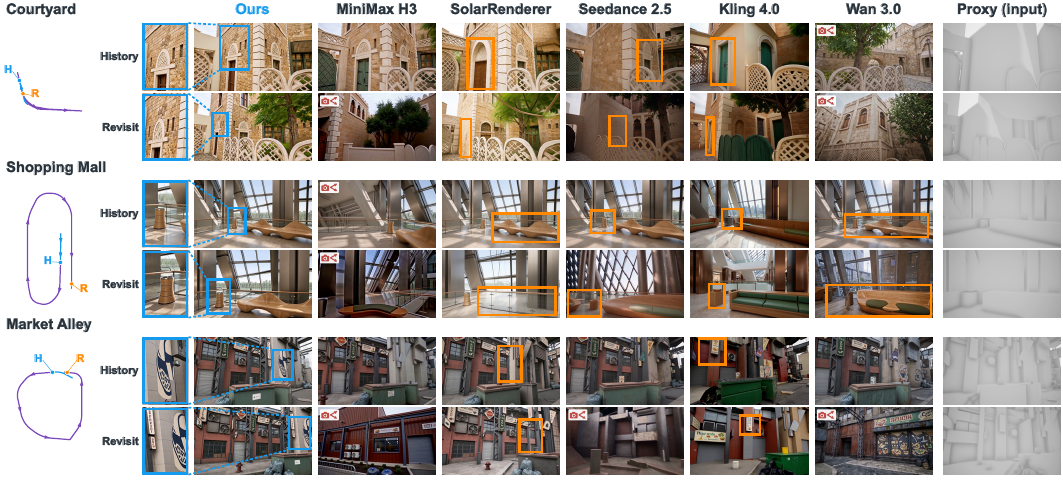}
  \caption{\textbf{Qualitative comparison on revisit events.}
    History and revisit frames under \textbf{different camera poses} from three scenes, comparing Ours, MiniMax H3~\cite{minimax2026h3}, SolarRenderer~\cite{fang2026solarrenderer}, Seedance~2.5~\cite{bytedance2026seedance25}, Kling~4.0~\cite{kuaishou2026kling40}, and Wan~3.0~\cite{alibaba2026wan30}. Blue boxes and dashed connecting lines indicate enlarged details from our model; orange boxes mark regions where baseline outputs change between the history and revisit frames. \protect\raisebox{-0.15ex}{\protect\includegraphics[height=1.4ex]{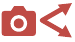}} indicates camera-motion mismatch with the proxy input. The rightmost column shows the corresponding proxy input frames. The left column shows the input-camera trajectories with direction arrows; H and R mark the history and revisit frames.}
  \label{fig:qualitative}
\end{figure*}
\endgroup

\paragraph{Memory as references.}
Recent omni-reference video models accept images and videos as context and read their relation to the target from the prompt~\cite{minimax2026h3}.
We provide the traced history frames as reference context to the diffusion model's self-attention, with a structured prompt identifying them as memory frames and specifying when their content reappears (\reff{fig:memory-mechanism}~(b); \refsupp{supp:data-engine}).
This supplies historical appearance without adding a dedicated memory module.
Alongside these references, the proxy video guides camera motion and structure: proxy and target tokens at corresponding patches share the same rotary position embedding (RoPE) coordinates.
Similar to SolarRenderer~\cite{fang2026solarrenderer}, this RoPE alignment provides a useful inductive bias for the spatial correspondence between proxy and target.
\par
\endgroup

\section{Benchmark}
\label{sec:benchmark}
\begingroup

To assess whether models recover historical appearance under proxy control, we introduce a benchmark with cross-view and same-pose revisits.
Existing benchmarks for world model memory, such as Orbia~\cite{lu2026orbia}, evaluate text-, action-, or camera-conditioned generation rather than generation conditioned on scene proxies.
Here, proxy geometry provides surface correspondences for evaluating recall across viewpoints, complemented by aligned comparisons at identical camera poses.

\paragraph{Cross-view revisits.}
To isolate memory from continuity in recent frames, we evaluate surfaces that disappear from view before the camera returns (\reff{fig:revisit-benchmark}).
For a history frame $H$ and revisit frame $R$ at times $t_H$ and $t_R$, let $\mathcal{F}(t)$ be the visible surfaces at time $t$.
The memory support $\mathcal{S}$ contains surfaces shared by $H$ and $R$ but unseen throughout the intervening absence interval $J$:
\begin{equation}
  \mathcal{S}=\big(\mathcal{F}(t_H)\cap\mathcal{F}(t_R)\big)\setminus\bigcup_{t\in J}\mathcal{F}(t),
  \qquad J=[t_H+\delta,\ t_R-\delta].
  \label{eq:memory-support}
\end{equation}
The margin $\delta$ allows the camera to leave and return, giving an absence duration $\Delta=t_R-t_H-2\delta$.
Only events with nonempty memory support are retained.

The suite contains 55 events from 11 maps, grouped into short, middle, and long absence-duration tiers.
Every model receives the real first frame of each clip and afterwards draws only on its own generated history, and surfaces visible in this first frame are removed from $\mathcal{S}$.
On occlusion-aware patch correspondences between $H$ and $R$ within $\mathcal{S}$, computed from the proxy geometry and recorded cameras, we compare the generated frames with DINOv2~\cite{oquab2023dinov2} and SigLIP~\cite{zhai2023siglip} features.

\paragraph{Same-pose revisits.}
To measure appearance consistency without viewpoint misalignment, this suite plays 12 trajectory segments forward and then in reverse, so that mirrored frames share the same camera.
We compare each model's own generated frames at mirrored pairs with PSNR, LPIPS~\cite{zhang2018lpips}, DINOv2, and SigLIP.
These comparisons cover the full frame and are reported separately from the cross-view memory support.
\refsupp{supp:benchmark} details the event selection, duration tiers, and scoring protocol.
\par
\endgroup

\section{Experiments}
\label{sec:experiments}

\begingroup
\vspace{4pt}
\paragraph{Implementation details.}
We train a proxy-conditioned video world model on \method{} with the memory mechanism in \refs{sec:method} for long-horizon appearance consistency.
We initialize the model from pretrained MiniMax H3 Ref2VA~\cite{minimax2026h3} and fine-tune it using LoRA on 158-frame clips (about 6.6\,s) at $1344\times768$ and 24\,FPS, varying the number of memory frames per clip.
To avoid degrading the CFG-distilled model during fine-tuning, we apply the DeCFG training adapter~\cite{modelscope2026diffsynth} and remove it at inference.
We use DMAD~\cite{yu2026dmad} for 4-step sampling with overlapping-window rollout, fixing the preceding window's generated tail as a prefix and appending only newly generated frames.

\vspace{4pt}
\paragraph{Baselines.}
We compare with the commercial models Seedance~2.5~\cite{bytedance2026seedance25}, Wan~3.0~\cite{alibaba2026wan30}, and Kling~4.0~\cite{kuaishou2026kling40} and the open-source models MiniMax H3~\cite{minimax2026h3} and SolarRenderer~\cite{fang2026solarrenderer}.
To standardize commercial models' different generation windows, we chain image-to-video generation in 5\,s chunks, using the shared first frame initially and the last generated frame thereafter, together with each chunk's caption.
This supports trajectories longer than a single generation window.
SolarRenderer~\cite{fang2026solarrenderer} uses its official causal 4-step model, which keeps block-causal history but retrieves no history frames.
Ours w/o memory retains the full model's weights, sampler, captions, and window overlap but removes the memory frames and their prompt, isolating the combined contribution of image and text memory conditioning.
\par
\endgroup

\begin{table}[t]
  \centering
  \small
  \caption{\textbf{Same-pose revisit results.}
    12 trajectories with 144 frame pairs per model, averaged with equal weight per trajectory.
    Each video is compared at its own corresponding forward and return frames.
    Bold and underline mark the best and second-best results.}
  \label{tab:same-pose}
  \renewcommand{\arraystretch}{1.10}
  \newcommand{\tabbody}{%
    \toprule
    \textbf{Method} & \textbf{PSNR}$\uparrow$ & \textbf{LPIPS}$\downarrow$ & \textbf{DINOv2}$\uparrow$ & \textbf{SigLIP}$\uparrow$ \\
    \midrule
    \multicolumn{5}{l}{\textit{Commercial models}} \\
    Seedance 2.5~\cite{bytedance2026seedance25} & 11.97 & 0.6186 & 0.4903 & 0.4687 \\
    Wan 3.0~\cite{alibaba2026wan30} & \underline{13.34} & 0.6212 & 0.4570 & 0.4542 \\
    Kling 4.0~\cite{kuaishou2026kling40} & 10.93 & 0.6748 & 0.3989 & 0.4187 \\
    \midrule
    \multicolumn{5}{l}{\textit{Open-source models}} \\
    MiniMax H3~\cite{minimax2026h3} & 10.78 & 0.6774 & 0.3761 & 0.4347 \\
    SolarRenderer~\cite{fang2026solarrenderer} & 12.45 & \underline{0.5650} & 0.5588 & \underline{0.5117} \\
    \midrule
    Ours w/o memory & 11.74 & 0.5816 & \underline{0.5665} & 0.5007 \\
    \rowcolor{oursteal!10}
    \textbf{Ours} & \textbf{18.85} & \textbf{0.2656} & \textbf{0.8727} & \textbf{0.7560} \\
    \bottomrule%
  }
  \sbox0{\setlength{\tabcolsep}{0pt}\begin{tabular}{lcccc}\tabbody\end{tabular}}%
  \setlength{\tabcolsep}{\dimexpr(\linewidth-\wd0)/10\relax}%
  \sbox0{\begin{tabular}{lcccc}\tabbody\end{tabular}}%
  \addtolength{\tabcolsep}{\dimexpr(\linewidth-\wd0)/10\relax}%
  \begin{tabular}{lcccc}\tabbody\end{tabular}
  \vspace{6pt}
\end{table}

\begingroup
\vspace{4pt}
\paragraph{Quantitative results.}
\reft{tab:cross-view,tab:same-pose} report results on cross-view and same-pose revisits, respectively.
On cross-view revisits, our model gives the best result on every tier and metric, raising the overall DINOv2 score from 0.5001 for SolarRenderer, the strongest baseline, to 0.6241.
On same-pose revisits, the margin is wider: our model reaches 18.85\,dB PSNR, while the open-source baselines stay below 12.5\,dB.
Removing memory brings the overall cross-view DINOv2 score down to 0.4958, on par with SolarRenderer, and lowers it on 51 of the 55 events; on same-pose revisits, it costs 7.10\,dB PSNR.
Since this variant shares the weights of our full model, the gain comes from the retrieved memory rather than from fine-tuning on our data.

\vspace{4pt}
\paragraph{Qualitative results.}
\reff{fig:qualitative} compares the history and revisit frames of each method.
At the revisit, our model restores fine details from the history frame, such as the carved pattern above the courtyard door, the wooden trash can in the shopping mall, and the graffiti on the alley wall.
The baselines fail in two ways.
Some fail to follow the camera motion specified by the proxy, so their revisit frames never return to the region shown in the history frame: MiniMax H3~\cite{minimax2026h3} in all three scenes, Wan~3.0 in the courtyard and the alley, and Seedance~2.5 in the alley.
When a baseline does return to that region, it often regenerates the content instead of restoring it.
SolarRenderer~\cite{fang2026solarrenderer}, which keeps block-causal history but retrieves no history frames, replaces the arched door with a plain wall and the curved bench with an empty railing.
Kling~4.0 turns the metal trash can into a wooden cabinet, and Wan~3.0 adds green cushions to the bench.
These examples show that a consistent revisit requires two capabilities of a proxy-conditioned world model: following the layout and camera motion specified by the proxy, and recalling the content it generated earlier.
\par
\endgroup

\vspace{6pt}
\section{Conclusion}
\label{sec:conclusion}
\begingroup
We introduce \method{}, the largest open-source synthetic rendering dataset for proxy-conditioned world modeling, with 461 scenes, aligned modalities, proxies at three fidelity levels, and diverse revisit trajectories.
Our geometry-guided memory mechanism retrieves historical appearance using proxy depth.
Trained on \method{}, the resulting model achieves the best revisit consistency among all compared models on our benchmark, which covers both cross-view and same-pose revisits.
\par
\endgroup

{
    \small
    \renewcommand{\refname}{References}
    \bibliographystyle{ieeenat_fullname}
    \bibliography{main}
}

\clearpage
\appendix
\maketitlesupplementary
\setcounter{figure}{0}
\setcounter{table}{0}
\renewcommand{\thefigure}{S\arabic{figure}}
\renewcommand{\thetable}{S\arabic{table}}
\renewcommand{\theHfigure}{supp.\arabic{figure}}
\renewcommand{\theHtable}{supp.\arabic{table}}
\addtocontents{toc}{\protect\setcounter{tocdepth}{2}}
\setcounter{tocdepth}{0}
\tableofcontents
\medskip

\section{Data Engine Details}
\label{supp:data-engine}

\subsection{Asset Proxies and Scene Assembly}
For each placed asset, the modeling agent inspects the original mesh, its local bounds, and matched reference views of the source appearance, white-box geometry, and material slots.
The agent uses those views to check the shape and placement of the proxy parts and then reviews the assembled proxies in the scene, prioritizing floors, walls, and major occluders.
We export one mesh per asset and detail level in the source asset's local coordinate frame and apply the original translation, rotation, and scale of each instance when assembling the proxy maps.
Unreal Engine landscapes follow a separate path: we sample terrain heights on a regular grid and triangulate cells with four valid heights.
All proxy levels share this terrain mesh.

\subsection{Trajectory Planning and Execution}
The planning agent specifies a starting pose, landmarks to visit, and a target duration. The coding agent implements this plan as a Python program that controls where the character walks and when it turns to look.
To choose waypoints, the coding agent inspects a top-down navigation view alongside a rendering of the same height slice. It can ask Unreal Engine to connect sparse points across a hall or specify a direct segment to guide the character through a doorway.
The preview returns the resolved three-dimensional waypoints, the path length, and the location of any gaps. The agent adjusts points around a gap and previews the connection again. It then copies the connected waypoints into a \texttt{follow} call inside a \texttt{recording} block.

In the original scene, Unreal Engine's path-following and character-movement components use capsule collision, floor following, and step-up behavior to move the character along the authored route.
The camera tracks a point ahead on the route with bounded angular velocity and acceleration to limit abrupt viewpoint changes.
After execution, the agent inspects the recorded trail and sampled camera frames. If a walk is interrupted, the recorded endpoint and heading help it identify which waypoints to edit before rerunning the program. In the castle traversal in \reff{fig:agentic-trajectory}, two attempts failed on the descent. The agent widened the turns at the landing and on the broad stairs, and the next run completed the route.

The code below is an example of using scripts to perform trajectory planning.

\par\addvspace{5pt}
\noindent\begin{minipage}{\linewidth}
\begin{lstlisting}[language=Python,basicstyle=\small\ttfamily,
  keywordstyle=\bfseries\color{blue!55!black},
  emph={recording,follow,act},emphstyle=\bfseries\color{teal!65!black},
  commentstyle=\itshape\color{black!60},stringstyle=\color{violet!70!black},
  showstringspaces=false,keepspaces=true,columns=fullflexible,
  backgroundcolor=\color{black!4},frame=single,framerule=0.3pt,
  rulecolor=\color{black!22},framesep=3pt,xleftmargin=4pt,xrightmargin=4pt]
with recording():
    # Walk to each (x, y, z) in meters.
    follow([
        # ... earlier waypoints ...
        (-53.96, -9.88, 12.443828125),
        (-52.36, -11.46, 12.443828125),
        (-51.88, -2.5, 12.443828125),
    ])
    # Turn in place over 3.5 seconds.
    # Relative yaw +80 deg, pitch +2 deg.
    act(3.5, move="", look=(80, 2))
\end{lstlisting}
\end{minipage}

\begin{figure*}[!t]
  \centering
  \includegraphics[width=\textwidth,height=0.66\textheight,keepaspectratio]{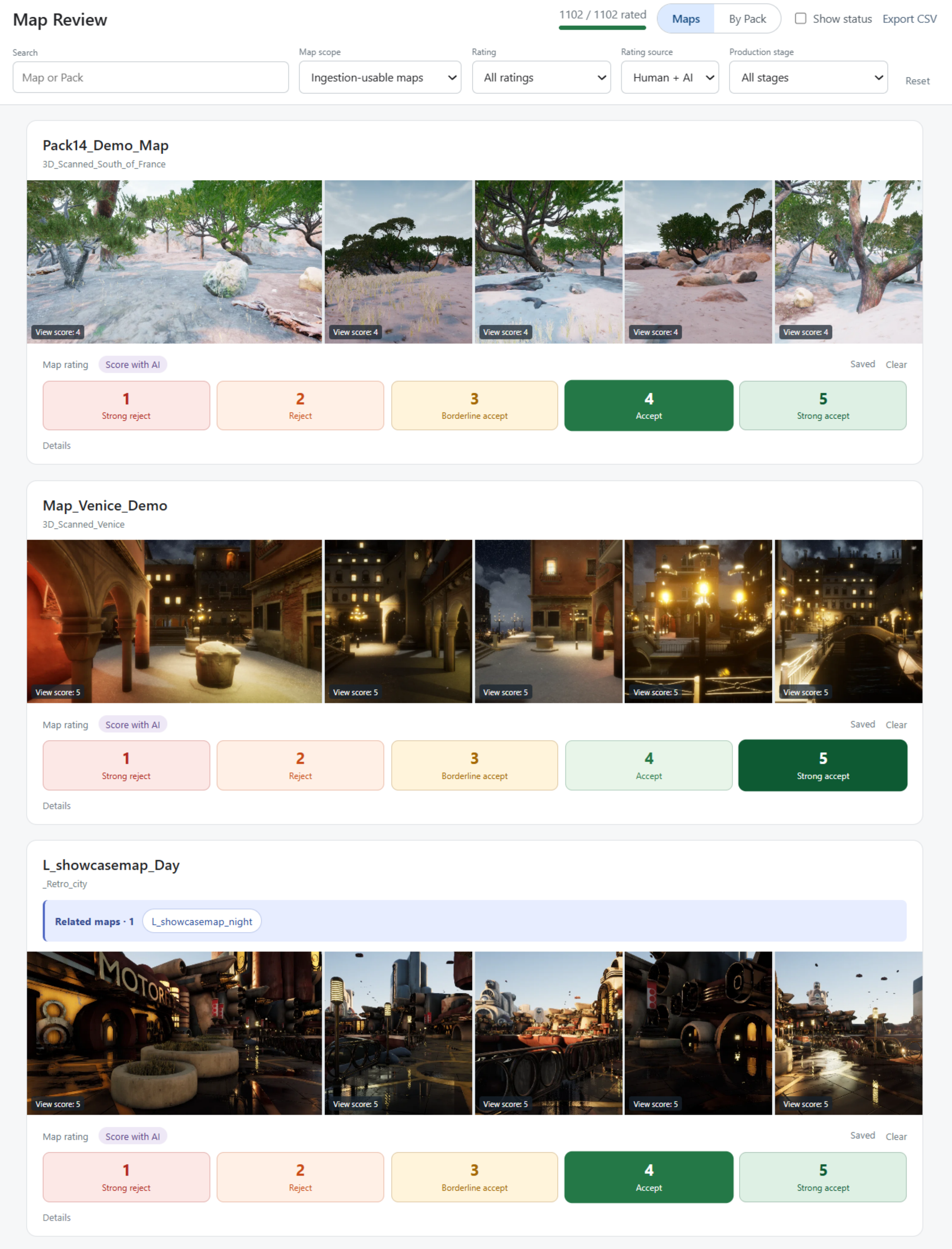}
  \caption{\textbf{Human map filtering interface.}
    Each map card presents reference images and the five rating options.
    The highlighted option shows the saved human rating.}
  \label{fig:human-filtering-ui}
\end{figure*}

\subsection{Synchronized Rendering}
We render synchronized clips in multiple modalities by replaying each recorded camera path in the original map and in every proxy map.
From the original scene, we export the game-engine RGB, which serves as the target, together with metric depth, surface normals, optical flow, and the material G-buffers albedo, roughness, and metallic.
Proxies are rendered as white-box videos with a uniform matte white material and as colored videos with flat part colors.
Both use neutral lighting with fixed exposure and no dynamic global illumination, and effects such as fog, atmosphere, particles, and decals are disabled, so that the proxy videos show only geometry and, for the colored variant, coarse color regions.
We also render metric depth for every proxy level.
All passes share frame indices, camera poses, and projection matrices.
We recover pixel intrinsics from the evaluated projection matrix and express camera poses as camera-to-world transforms with OpenCV camera axes (right, down, and forward) and translations in meters.
Depth stores the metric distance along the camera's forward axis, with zero reserved for background and invalid pixels.

\subsection{Visual Quality Filtering}
For map-level filtering, we first select representative views of each map using an asset-density heuristic.
Then reviewers inspect reference images and assign a rating from 1 to 5 using the graphical user interface shown in \reff{fig:human-filtering-ui}.
We retain maps rated 3 or higher.

Rendered frames still contain potential failures.
For example, missing structures or spurious occluders in a proxy may break the correspondence between condition and target, while camera clipping or a stuck camera may produce unusable motion.
An inspection agent compares original RGB and white-box frames at matching frame indices and marks intervals that fail any of three checks: \emph{structural integrity}, whether the proxy preserves the scene's main structures at the intended level of abstraction; \emph{trajectory viability}, whether the camera moves without clipping or getting stuck; and \emph{visual usability}, whether the view is not dominated by occluders or nearby walls.
We discard the invalid intervals and retain the clean portions of each trajectory.
When filtering retains clean intervals, we extend each localized severe defect by 12 frames on either side, clip the interval to the trajectory bounds, and discard the union of the extended intervals.
This margin corresponds to 0.5\,s at 24\,FPS.
Pervasive defects such as missing floors or corrupted renders can disqualify the entire trajectory.

\begin{figure*}[!t]
  \centering
  \includegraphics[width=0.93\textwidth]{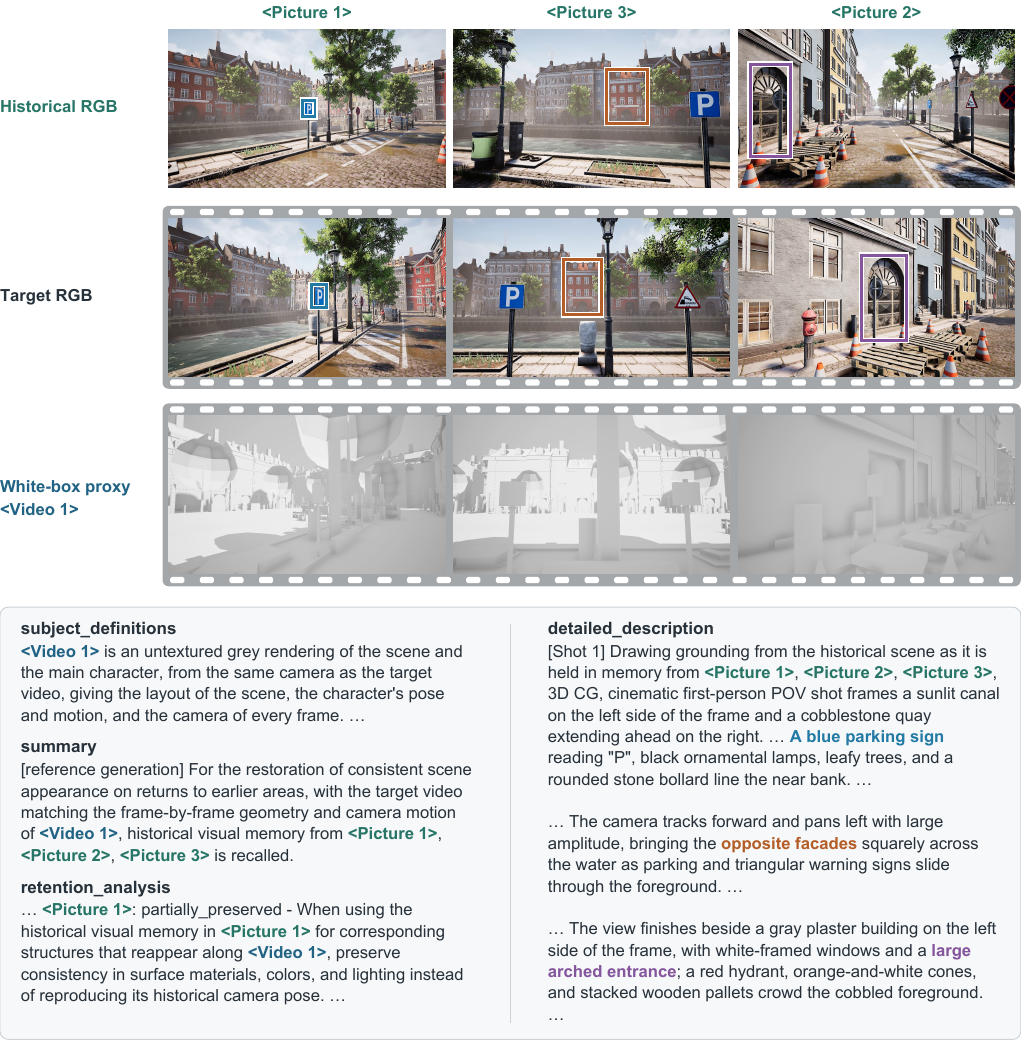}
  \caption{\textbf{Structured training prompt.}
    Each column pairs a historical RGB observation with a target view of the same landmark for illustration.
    From left to right, the camera passes a parking sign, turns toward the red-brick facade across the canal, and returns to an arched entrance.
    The bottom row shows the white-box proxy (\texttt{<Video~1>}) at the same camera poses as the target RGB.}
  \label{fig:structured-prompt-harbour}
\end{figure*}

\subsection{Clip Extraction and Structured Prompts}
Recent work~\cite{wan2025wan,minimax2026h3} highlights the role of captioning and prompt design in controllable video generation.
We therefore annotate each clip with a high-quality structured prompt.
Following MiniMax H3~\cite{minimax2026h3}, we use a template to describe the conditioning inputs and their roles.
The stored prompt uses \texttt{subject\_definitions} to identify inputs, \texttt{summary} to state the generation task, and \texttt{retention\_analysis} to specify how input attributes carry over to the target.
The \texttt{detailed\_description} field incorporates the visual caption and can also refer to the conditioning inputs.
Tags such as \texttt{<Video~1>} and \texttt{<Picture~$k$>} refer to the proxy video and memory references, respectively.
We use the same prompt structure during training and inference, so that inference prompts stay close to the training distribution~\cite{wan2025wan}.

A captioning agent uses sampled target RGB frames and recorded camera actions to describe the opening view, camera motion, and closing view.
The caption contains visible objects, materials, colors, lighting, and readable text.
For the 158-frame training configuration, each retained interval is split into consecutive, non-overlapping windows starting at its first frame.
A remaining segment shorter than 158 frames is dropped.

Our annotations also include memory references and their temporal relationships to the target clip.
We use proxy depth and recorded camera poses to reproject surfaces from sampled target frames into earlier frames, checking depth consistency to measure geometric co-visibility.
\reff{fig:memory-mechanism}~(a) illustrates how sparse history-point projections can underestimate target coverage and reverse reference rankings in a constructed scene.
Among earlier frames that precede the clip by a fixed margin, we greedily select references that cover the most target surface not yet covered and retrieve the corresponding original RGB frames.
For the timed prompt variant, \texttt{retention\_analysis} specifies when each reference's content reappears in the target clip, based on the co-visible intervals.
\reff{fig:structured-prompt-harbour} shows how a recorded prompt uses three earlier RGB views to maintain appearance as the camera revisits the scene.

\subsection{Trajectory-Level Distributions}
\label{supp:trajectory-distributions}

\begin{figure*}[!t]
  \centering
  \includegraphics[width=\textwidth]{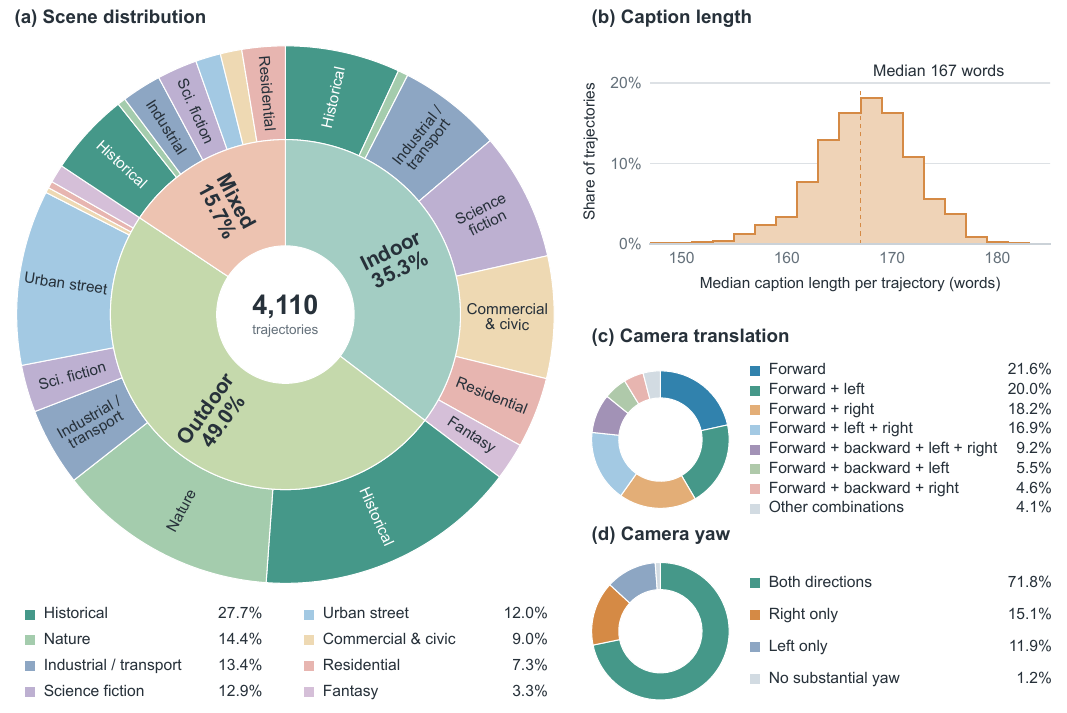}
  \caption{\textbf{Trajectory-level statistics for World Render.}
    (a) The inner ring groups trajectories by environment, and the outer ring breaks each environment down by scene category. The legend gives each category's share of all retained trajectories.
    (b) Distribution of median caption length across the retained windows of each trajectory.
    (c) Dominant camera translation directions and (d) substantial yaw directions are derived from recorded camera poses over the retained spans.}
  \label{fig:supp-trajectory-distributions}
\end{figure*}

\reff{fig:supp-trajectory-distributions} summarizes all 4,110 retained trajectories.
After removing caption wrappers and conditioning tags, we count the words in each retained window's visual caption and take the median across windows for each trajectory.
For motion, we measure displacement and yaw in steps of up to 12 frames within each contiguous retained span.
We project horizontal displacements onto the camera heading and right axes and measure elevation along the world vertical.
We keep projected components with speed at least 0.20\,m/s and magnitude at least 34\% of the planar displacement for horizontal motion or 20\% of the 3D displacement for vertical motion.
A direction is dominant when its retained projected distance reaches 0.75\,m and 15\% of the total sampled travel after speed filtering.
For yaw, changes of at least 15$^\circ$/s contribute to the accumulated rotation for each direction, which is classified as substantial at 30$^\circ$.

\subsection{Data production orchestration.}
\begin{figure}[!ht]
  \centering
  \includegraphics[width=\linewidth]{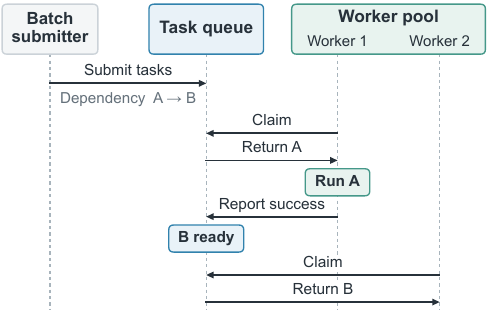}
  \caption{\textbf{Data production orchestration.} The submitted dependency $A\to B$ requires $A$ to succeed before $B$ can be claimed. Here, one worker completes $A$ and another claims $B$.}
  \label{fig:production-orchestration}
\end{figure}

We use a Python-based task queue to coordinate production across maps (\reff{fig:production-orchestration}). The batch specifies which tasks depend on one another, and workers claim ready tasks on their assigned routes. 
Task dependencies exist in various stages.
For example, for each map, the rendering task becomes eligible only after proxy construction and trajectory recording both succeed.
The task queue handles this task dependency internally and orchestrates the data production in a flexible and elastic manner.

\section{Benchmark Details}
\label{supp:benchmark}

\subsection{Revisit Event Construction}
Using the memory support in \refeq{eq:memory-support}, a revisit event on trajectory $\tau$ is the quadruple $e=(\tau,t_H,t_R,\mathcal{S})$ with nonempty $\mathcal{S}$.
A surface that briefly reappears during the absence interval $J$ drops out of $\mathcal{S}$, while the rest of the event remains valid.
The transition margin $\delta$ gives the camera time to leave after $H$ and to return before $R$.
Without this margin, surfaces still visible immediately after $H$ would be excluded, leaving only slivers at the image border.

\subsection{Generation and Scoring}
To keep a model from hacking self-consistency with over-smoothed, simple textures, every model receives the real first frame $I_0$ of each clip, taken at time $t_0$, and afterwards draws only on its own generated history.
Each clip starts shortly before the history frame $H$, so that every model generates $H$ from nearly the same style real appearance, before long-horizon degradation sets in, which keeps the comparison fair.
To prevent leakage from the input first frame, we remove surfaces visible in $I_0$ from the memory support, $\mathcal{S}\leftarrow\mathcal{S}\setminus\mathcal{F}(t_0)$, so the model must recall the generated new content from $H$.
We compute occlusion-aware patch correspondences between $H$ and $R$ from the proxy geometry and recorded cameras.
The correspondences within the memory support $\mathcal{S}$ form a fixed set $\mathcal{C}$ of patch pairs $(a,b)$, with $a$ in $H$ and $b$ in $R$, on which we evaluate each model.
Following Orbia~\cite{lu2026orbia}, we compare DINOv2 features~\cite{oquab2023dinov2} $f_H$ and $f_R$ of the generated frames and take the best match within a one-patch neighborhood $\mathcal{N}$:
\begin{equation}
  s_{\rightarrow}=\frac{1}{|\mathcal{C}|}\sum_{(a,b)\in\mathcal{C}}\max_{b'\in\mathcal{N}(b)}f_H(a)^{\top}f_R(b').
  \label{eq:dino-score}
\end{equation}
We define the backward score $s_{\leftarrow}$ symmetrically over $\mathcal{N}(a)$ and report the mean $s=(s_{\rightarrow}+s_{\leftarrow})/2$.
The neighborhood tolerates small misalignment between the generated content and the proxy geometry.
We also report SigLIP~\cite{zhai2023siglip} similarity on $\mathcal{C}$.
Besides this cross-view memory consistency, we also evaluate appearance consistency when the camera returns to exactly the same pose.
We construct such revisits by playing a trajectory segment forward and then in reverse, so that each frame has a mirrored frame with the same camera; the proxies and cameras follow the same frame mapping.
Each model generates the full sequence under the same protocol, and we compare its own generated frames at fixed mirrored pairs over the full frame with PSNR and LPIPS~\cite{zhang2018lpips}, together with DINOv2 and SigLIP similarity between patches at the same position, without neighborhood matching.
For PSNR, we average the MSE over the pairs of a trajectory before converting it to decibels.

\subsection{Benchmark Composition}
We search 119 held-out trajectories from 14 maps with $\delta=2$\,s and keep events with $\Delta\geq7$\,s and at least 256 patches of $R$ in $\mathcal{S}$, which yields 468 candidate events from 76 trajectories in 11 maps.
We group events by absence duration $\Delta$ into short $[7,15)$\,s, middle $[15,30)$\,s, and long ($\geq30$\,s) tiers, and select one event per trajectory, favoring larger memory supports under per-tier quotas and a per-map cap.
After excluding one event from the initial selection, the benchmark contains 55 events (29 short, 20 middle, 6 long) from 11 maps, with 20\,min 27\,s of video and absence durations from 7 to 76\,s.
We average scores with equal weight per event and report each tier separately.
For same-pose revisits, we select by visual inspection 12 trajectories from 9 maps, at most two per map.
Each plays 217 consecutive frames forward and the preceding 216 frames in reverse, which gives an 18\,s sequence in which frames $t$ and $432-t$ share the same camera, and we score 12 fixed pairs per trajectory separated by 12 to 16\,s.
Because the scored region is the full frame and may include content that stays in view between the paired frames, we report these revisits separately from the 55 events.

\section{Model Implementation Details}
\label{supp:implementation}

\subsection{Training Conditions}
The model in \refs{sec:experiments} uses a 158-frame proxy clip at $1344\times768$ and 24\,FPS as video conditioning.
Its training target is the original RGB at the same frame indices.
The prompt incorporates a visual caption of the target clip and identifies the proxy and any reference images by tag.
We also retain windows for which the retrieval finds no usable historical references.

\subsection{Visibility Test for Training References}
For the coarse-proxy training configuration, we sample target frames every 12 frames from the start of the window and include its last frame.
We sample their positive, finite depth values on a 32-pixel grid and unproject the sampled pixels into 3D.
For a window starting at frame $s$, eligible historical frames lie on a 12-frame grid anchored at the start of the trajectory and satisfy $h<s-24$.
In each candidate frame $h$, a point must project inside the image in front of the camera, at a pixel with valid proxy depth $d_h$.
We count the point as visible if its projected depth $z_h$ satisfies
\begin{equation}
  |z_h-d_h| \leq 0.15\,\mathrm{m} + 0.03d_h.
  \label{eq:supp-training-visibility}
\end{equation}
Coverage counts samples across the target frames, so a surface observed in multiple target frames can contribute multiple samples.
When the clip's original first frame is supplied as a condition, we mark the samples visible in that frame as covered before selecting historical references.
The historical references then prioritize surfaces the opening view does not show.

\subsection{Commercial Baseline Inference}
\label{supp:commercial-baselines}
All baseline models are supplied with the same white-box proxy video as our model, including the commercial baseline models.
For each 5\,s chunk, we pass the matching segment as a reference video and prompt the model to follow its camera motion and coarse scene layout.
We pair the chunk caption with the shared first frame for the first chunk and the previous chunk's final generated frame thereafter.

\section{Additional Quantitative Results}
\label{supp:additional-quant}

While \reft{tab:cross-view} in the main paper evaluates cross-view revisit consistency (bidirectional DINOv2 and reprojected SigLIP), \reft{tab:supp-additional-quant} compares all commercial and open-source baselines on five complementary metrics of perceptual video quality, temporal stability, and proxy alignment over the same 55-event cross-view benchmark.

\paragraph{Metrics.}
We evaluate five auxiliary metrics:
\emph{aesthetic quality} (CLIP ViT-L/14 with LAION aesthetic head, scaled by $1/10$),
\emph{imaging quality} (MUSIQ-SPAQ with 512\,px long-edge resizing, scaled by $1/100$),
\emph{background consistency} (CLIP ViT-B/32 similarity across adjacent frames and relative to each clip's opening frame),
\emph{flow-warp flicker} (low-pass RGB $L_1$ warp residual on an 8-bit scale over forward--backward consistent RAFT optical flow across all adjacent frame pairs, including window boundaries), and
\emph{proxy track error} (diagonal-normalized mean 2D deviation between offline CoTracker3 tracks on the generated video and the input white-box proxy).
For the three clip-level metrics (aesthetic quality, imaging quality, and background consistency), each video is split into the fewest equal-length contiguous segments of at most 144 frames at 24\,FPS and aggregated by frame count; all metrics are then averaged with equal weight per event.

\begin{table}[!t]
  \centering
  \footnotesize
  \caption{\textbf{Additional quantitative comparison on video quality, temporal stability, and proxy alignment.}
    Case-averaged scores over all 55 cross-view revisit events for all commercial and open-source baselines in \reft{tab:cross-view}.
    Bold and underline mark the best and second-best results in each column.}
  \label{tab:supp-additional-quant}
  \renewcommand{\arraystretch}{1.12}
  \newcommand{\tabbody}{%
    \toprule
    & \multicolumn{2}{c}{\textbf{Perceptual}} & \multicolumn{3}{c}{\textbf{Temporal \& Alignment}} \\
    \cmidrule(lr){2-3}\cmidrule(lr){4-6}
    \textbf{Method} & \textbf{Aesth.}$\uparrow$ & \textbf{Imag.}$\uparrow$ & \textbf{BG Cons.}$\uparrow$ & \textbf{Flicker}$\downarrow$ & \textbf{Track}$\downarrow$ \\
    \midrule
    \multicolumn{6}{l}{\textit{Commercial models}} \\
    Seedance 2.5~\cite{bytedance2026seedance25} & 0.5466 & 0.5866 & \underline{0.9305} & \underline{1.5183} & 0.3690 \\
    Wan 3.0~\cite{alibaba2026wan30} & \underline{0.5816} & 0.6579 & 0.9277 & 1.9830 & 0.4552 \\
    Kling 4.0~\cite{kuaishou2026kling40} & \textbf{0.6067} & 0.6788 & 0.9231 & 1.5542 & 0.3554 \\
    \midrule
    \multicolumn{6}{l}{\textit{Open-source models}} \\
    MiniMax H3~\cite{minimax2026h3} & 0.5470 & 0.6440 & \textbf{0.9369} & \textbf{1.3453} & 0.3360 \\
    SolarRenderer~\cite{fang2026solarrenderer} & 0.5679 & \underline{0.6988} & 0.9256 & 1.5568 & \textbf{0.3264} \\
    \midrule
    \rowcolor{oursteal!10}
    \textbf{Ours} & 0.5535 & \textbf{0.7085} & 0.9199 & 1.6329 & \underline{0.3267} \\
    \bottomrule%
  }
  \sbox0{\setlength{\tabcolsep}{0pt}\begin{tabular}{lccccc}\tabbody\end{tabular}}%
  \setlength{\tabcolsep}{\dimexpr(\linewidth-\wd0)/12\relax}%
  \sbox0{\begin{tabular}{lccccc}\tabbody\end{tabular}}%
  \addtolength{\tabcolsep}{\dimexpr(\linewidth-\wd0)/12\relax}%
  \begin{tabular}{lccccc}\tabbody\end{tabular}

  \vspace{2pt}
  \begin{minipage}{\linewidth}
    \footnotesize
    Aesthetic quality (\textbf{Aesth.}), imaging quality (\textbf{Imag.}), background consistency (\textbf{BG Cons.}), flow-warp flicker (\textbf{Flicker}, 8-bit scale), and CoTracker3 proxy tracking error (\textbf{Track}).
  \end{minipage}
\end{table}

\paragraph{Results.}
Paired with the revisit gains in \reft{tab:cross-view} ($+$0.1240 DINOv2 and $+$0.0493 SigLIP over SolarRenderer~\cite{fang2026solarrenderer}), \reft{tab:supp-additional-quant} shows that \emph{Ours} achieves the highest imaging quality (0.7085 vs.\ 0.6988 for SolarRenderer and 0.6788 for Kling~4.0~\cite{kuaishou2026kling40}) and near-tied best proxy tracking error (0.3267 vs.\ 0.3264 for SolarRenderer).
All three commercial models exhibit substantially larger proxy tracking errors---0.3554 for Kling~4.0, 0.3690 for Seedance~2.5~\cite{bytedance2026seedance25}, and 0.4552 for Wan~3.0~\cite{alibaba2026wan30}---alongside lower imaging quality (0.5866--0.6788).
Notably, while both \emph{Ours} and SolarRenderer adhere much more closely to the input proxy trajectories than the remaining baselines (Track 0.3264--0.3267 vs.\ 0.3360--0.4552), neither achieves the highest scores on generic temporal stability (background consistency and flow-warp flicker), where MiniMax H3~\cite{minimax2026h3} and Seedance~2.5 lead despite higher tracking error and the lowest revisit scores in \reft{tab:cross-view} (0.3734 and 0.4057 DINOv2; cf.\ the camera-motion drift in \reff{fig:qualitative}).
These lower temporal scores are potentially due to rapid viewpoint changes along the prescribed camera trajectories: following large camera motions faithfully makes adjacent-frame appearance matching and optical-flow alignment more challenging than generating smoother, lower-motion trajectories.
On aesthetic quality, Kling~4.0 (0.6067) and Wan~3.0 (0.5816) rank highest, while \emph{Ours} remains competitive (0.5535) and outperforms MiniMax H3 (0.5470) and Seedance~2.5 (0.5466).

\section{Ablation Studies}
\label{supp:ablations}

We perform four controlled ablation studies on the 55-event cross-view revisit benchmark to isolate the contribution of each component: \reft{tab:supp-retrieval-ablation} compares memory tracing against alternative retrieval strategies under a fixed generator, \reft{tab:supp-tracing-factors} analyzes the internal design factors of memory tracing, \reft{tab:supp-component-ablation} evaluates task LoRA adaptation and memory conditioning, and \reft{tab:supp-multidetail-ablation} examines multi-detail proxy training across coarse, medium, and fine white-box inputs.

\begin{table*}[!t]
  \centering
  \footnotesize
  \definecolor{rankfirst}{HTML}{F9C6C2}
  \definecolor{ranksecond}{HTML}{FDE0B6}
  \definecolor{rankthird}{HTML}{FEF4C2}
  \newcommand{\best}[1]{\cellcolor{rankfirst}\textbf{#1}}
  \newcommand{\second}[1]{\cellcolor{ranksecond}#1}
  \newcommand{\third}[1]{\cellcolor{rankthird}#1}
  \newcommand{\swatch}[2]{{\setlength{\fboxsep}{1.5pt}\colorbox{#1}{#2}}}
  \caption{\textbf{Comparison of memory tracing against alternative retrieval strategies on the 55-event cross-view revisit benchmark.}
    All methods share the same fine-tuned generator, overlapping rollout, prompt template, and per-window reference budget $K \in [0, 6]$; only the historical frame selection rule varies.
    We report case-averaged bidirectional DINOv2 and reprojected SigLIP across absence-duration tiers and over all 55 events.
    Shading marks the \swatch{rankfirst}{\textbf{first}}, \swatch{ranksecond}{second}, and \swatch{rankthird}{third} best scores in each column.}
  \label{tab:supp-retrieval-ablation}
  \renewcommand{\arraystretch}{1.15}
  \newcommand{\tabbody}{%
    \toprule
    & & & \multicolumn{2}{c}{\textbf{Short (29)}} & \multicolumn{2}{c}{\textbf{Middle (20)}} & \multicolumn{2}{c}{\textbf{Long (6)}} & \multicolumn{2}{c}{\textbf{All (55)}} \\
    \cmidrule(lr){4-5}\cmidrule(lr){6-7}\cmidrule(lr){8-9}\cmidrule(lr){10-11}
    \textbf{Retrieval Strategy} & \textbf{Memory Indexing} & \textbf{Selection} & \textbf{DINOv2}$\uparrow$ & \textbf{SigLIP}$\uparrow$ & \textbf{DINOv2}$\uparrow$ & \textbf{SigLIP}$\uparrow$ & \textbf{DINOv2}$\uparrow$ & \textbf{SigLIP}$\uparrow$ & \textbf{DINOv2}$\uparrow$ & \textbf{SigLIP}$\uparrow$ \\
    \midrule
    Context-as-Memory retrieval~\cite{yu2025contextmemory} & 2D FoV & Ray match & 0.5328 & 0.6956 & 0.5815 & 0.7154 & 0.4501 & 0.6676 & 0.5415 & 0.6997 \\
    Camera FoV overlap & 3D frustum & Top-$K$ & 0.5657 & 0.7111 & \third{0.6610} & 0.7431 & 0.5092 & 0.6855 & 0.5942 & 0.7199 \\
    H$\rightarrow$T (Proxy, Top-$K$) & Proxy depth & H$\rightarrow$T top-$K$ & 0.5789 & \third{0.7181} & 0.6476 & 0.7411 & \third{0.5245} & 0.6837 & 0.5979 & 0.7227 \\
    H$\rightarrow$T (MoGe-2, Top-$K$)~\cite{wang2025moge2} & Est.\,/ proxy & H$\rightarrow$T top-$K$ & \third{0.5840} & 0.7146 & 0.6577 & \third{0.7452} & \second{0.5273} & \second{0.6975} & \third{0.6046} & \third{0.7239} \\
    WorldCrafter retrieval~\cite{yu2026worldcrafter} & 3D frustum & Greedy cov. & \second{0.5953} & \second{0.7201} & \second{0.6812} & \second{0.7502} & 0.4845 & \third{0.6967} & \second{0.6145} & \second{0.7285} \\
    \midrule
    \textbf{Memory tracing (Ours)} & Proxy depth & T$\rightarrow$H greedy & \best{0.5963} & \best{0.7206} & \best{0.6881} & \best{0.7572} & \best{0.5455} & \best{0.7060} & \best{0.6241} & \best{0.7323} \\
    \bottomrule%
  }
  \sbox0{\setlength{\tabcolsep}{0pt}\begin{tabular}{lll@{\hspace{8pt}}cccccccc}\tabbody\end{tabular}}%
  \setlength{\tabcolsep}{\dimexpr(\textwidth-\wd0)/20\relax}%
  \sbox0{\begin{tabular}{lll@{\hspace{8pt}}cccccccc}\tabbody\end{tabular}}%
  \addtolength{\tabcolsep}{\dimexpr(\textwidth-\wd0)/20\relax}%
  \begin{tabular}{lll@{\hspace{8pt}}cccccccc}\tabbody\end{tabular}

  \vspace{2pt}
  \begin{minipage}{\textwidth}
    \footnotesize
    H$\rightarrow$T and T$\rightarrow$H denote history-to-target and target-to-history projection, respectively.
    ``Est.\,/ proxy'' estimates historical metric depth with MoGe-2~\cite{wang2025moge2} from generated RGB frames and checks consistency against target proxy depth.
  \end{minipage}
\end{table*}

\begin{table*}[!t]
  \centering
  \footnotesize
  \captionsetup{skip=5pt}
  \newcommand{\yes}{\textcolor{checkgreen}{\ding{51}}}
  \newcommand{\no}{\textcolor{crossred!75}{\ding{55}}}
  \caption{\textbf{Design-factor ablation of memory tracing on the 55-event cross-view revisit benchmark.}
    Under the same generator, rollout, and per-window budget $K \in [0, 6]$ as \reft{tab:supp-retrieval-ablation}, we ablate three components of our depth-indexed retrieval framework: history depth source (rendered proxy vs.\ MoGe-2~\cite{wang2025moge2} RGB depth), selection rule (greedy target-surface coverage with continuation pre-coverage vs.\ independent top-$K$ ranking), and projection direction (T$\rightarrow$H vs.\ H$\rightarrow$T).
    Bold and underline mark the best and second-best scores in each column.}
  \label{tab:supp-tracing-factors}
  \renewcommand{\arraystretch}{1.14}
  \newcommand{\tabbody}{%
    \toprule
    & \multicolumn{3}{c}{\textbf{Design Factors}} & \multicolumn{2}{c}{\textbf{Short (29)}} & \multicolumn{2}{c}{\textbf{Middle (20)}} & \multicolumn{2}{c}{\textbf{Long (6)}} & \multicolumn{2}{c}{\textbf{All (55)}} \\
    \cmidrule(lr){2-4}\cmidrule(lr){5-6}\cmidrule(lr){7-8}\cmidrule(lr){9-10}\cmidrule(lr){11-12}
    \textbf{Variant} & \textbf{Proxy} & \textbf{Greedy} & \textbf{T$\rightarrow$H} & \textbf{DINOv2}$\uparrow$ & \textbf{SigLIP}$\uparrow$ & \textbf{DINOv2}$\uparrow$ & \textbf{SigLIP}$\uparrow$ & \textbf{DINOv2}$\uparrow$ & \textbf{SigLIP}$\uparrow$ & \textbf{DINOv2}$\uparrow$ & \textbf{SigLIP}$\uparrow$ \\
    \midrule
    H$\rightarrow$T (MoGe-2, Top-$K$)~\cite{wang2025moge2} & \no & \no & \no & 0.5840 & 0.7146 & 0.6577 & 0.7452 & 0.5273 & 0.6975 & 0.6046 & 0.7239 \\
    H$\rightarrow$T (Proxy, Top-$K$) & \yes & \no & \no & 0.5789 & 0.7181 & 0.6476 & 0.7411 & 0.5245 & 0.6837 & 0.5979 & 0.7227 \\
    H$\rightarrow$T (MoGe-2, Greedy)~\cite{wang2025moge2} & \no & \yes & \no & 0.5859 & 0.7194 & 0.6654 & 0.7466 & 0.5263 & \underline{0.7034} & 0.6083 & 0.7275 \\
    H$\rightarrow$T (Proxy, Greedy) & \yes & \yes & \no & \textbf{0.5964} & \textbf{0.7227} & \underline{0.6843} & \underline{0.7571} & \textbf{0.5460} & 0.6981 & \underline{0.6229} & \textbf{0.7325} \\
    \rowcolor{oursteal!10}
    \textbf{Memory tracing (Ours)} & \yes & \yes & \yes & \underline{0.5963} & \underline{0.7206} & \textbf{0.6881} & \textbf{0.7572} & \underline{0.5455} & \textbf{0.7060} & \textbf{0.6241} & \underline{0.7323} \\
    \bottomrule%
  }
  \sbox0{\setlength{\tabcolsep}{0pt}\begin{tabular}{lccc@{\hspace{8pt}}cccccccc}\tabbody\end{tabular}}%
  \setlength{\tabcolsep}{\dimexpr(\textwidth-\wd0)/22\relax}%
  \sbox0{\begin{tabular}{lccc@{\hspace{8pt}}cccccccc}\tabbody\end{tabular}}%
  \addtolength{\tabcolsep}{\dimexpr(\textwidth-\wd0)/22\relax}%
  \begin{tabular}{lccc@{\hspace{8pt}}cccccccc}\tabbody\end{tabular}

  \vspace{2pt}
  \begin{minipage}{\textwidth}
    \footnotesize
    Design factors: rendered historical proxy depth (\textbf{Proxy}), greedy target-surface coverage with continuation pre-coverage (\textbf{Greedy}), and target-to-history projection (\textbf{T$\rightarrow$H}).
  \end{minipage}
\end{table*}

\subsection{Memory Retrieval Strategies}
\label{supp:ablation-retrieval}

\paragraph{Evaluation protocol.}
All retrieval variants in \reft{tab:supp-retrieval-ablation,tab:supp-tracing-factors} share the same fine-tuned generator (MiniMax H3 Ref2VA~\cite{minimax2026h3} with task LoRA trained via DeCFG~\cite{modelscope2026diffsynth} and 4-step DMAD~\cite{yu2026dmad}), deterministic 4-step Euler sampling ($1344\times768$, 24\,FPS), 158-frame overlapping rollout (1-frame continuation), causal self-rollout history, and structured prompt template.
In each window, memory tracing sets the per-window reference budget $K \in [0, 6]$ on the causal 12-frame candidate grid ($h < s - 24$) after filtering views that add fewer than 30 newly covered target samples, yielding 546 reference slots across 219 windows ($K=0$ on opening windows).
Every baseline selects up to $K$ frames from the same candidate grid, and prompt reappearance spans are computed from the selected frames under the same proxy visibility criterion (\refeq{eq:supp-training-visibility}).

\paragraph{Comparison with retrieval baselines (\reft{tab:supp-retrieval-ablation}).}
We compare memory tracing against five alternative retrieval strategies:
\begin{itemize}
  \item \emph{Context-as-Memory retrieval}~\cite{yu2025contextmemory} adapts the horizontal-plane ray-intersection rule (FOV+Non-adj) over 0.1--30\,m using recorded poses and intrinsics, sampling across consecutive candidate groups up to budget $K$.
  \item \emph{Camera FoV overlap} draws 10,000 volume samples per target frustum (0.1--20\,m) and selects the top $K$ historical views by mean frustum containment.
  \item \emph{WorldCrafter retrieval}~\cite{yu2026worldcrafter} adapts the trajectory max-coverage selector over 0.1--30\,m ($10\times10\times10$ frustum grid), greedily maximizing upcoming frustum coverage conditioned on the continuation anchor and prior selections.
  \item \emph{H$\rightarrow$T (Proxy / MoGe-2, Top-$K$)} unprojects points from each historical depth map (32-pixel stride) into sampled target views, ranks candidates independently by the fraction passing target proxy depth consistency (\refeq{eq:supp-training-visibility}), and selects the top $K$. The Proxy variant uses rendered historical proxy depth, whereas MoGe-2~\cite{wang2025moge2} estimates metric depth with MoGe-2 ViT-L from each generated RGB candidate given the recorded horizontal FoV.
\end{itemize}
\reft{tab:supp-retrieval-ablation} shows that memory tracing ranks first on every absence-duration tier and both metrics (0.6241 DINOv2, 0.7323 SigLIP overall).
Compared with WorldCrafter retrieval~\cite{yu2026worldcrafter}, the strongest pose-only baseline, memory tracing improves overall consistency by 0.0097 DINOv2 (0.6241 vs.\ 0.6145) and 0.0038 SigLIP (0.7323 vs.\ 0.7285).
Although frustum coverage remains competitive on short and middle revisits, its performance drops sharply on long revisits ($\ge 30$\,s, $n=6$), where occlusion-aware depth indexing widens the DINOv2 margin to 0.0610 (0.5455 vs.\ 0.4845).
Memory tracing also outperforms Camera FoV overlap by 0.0299 DINOv2 and 0.0124 SigLIP, and Context-as-Memory retrieval~\cite{yu2025contextmemory} (which retrieves 144 of 546 slots under its stricter planar ray test) by 0.0826 DINOv2 and 0.0326 SigLIP.
Against independent forward depth projection, memory tracing leads H$\rightarrow$T (Proxy, Top-$K$) by 0.0262 DINOv2 and 0.0096 SigLIP, and H$\rightarrow$T (MoGe-2, Top-$K$) by 0.0195 DINOv2 and 0.0085 SigLIP.

\paragraph{Design-factor analysis (\reft{tab:supp-tracing-factors}).}
\reft{tab:supp-tracing-factors} disentangles the three internal design choices of our depth-indexed retrieval framework: history depth source, selection strategy, and projection direction.
For the greedy H$\rightarrow$T variants, depth-consistent forward hits are mapped onto the same target sampling grid, pre-covered by the continuation view, and selected greedily up to budget $K$.
Three trends emerge:
(1)~\emph{Greedy target-surface coverage drives the largest gain}: replacing independent top-$K$ ranking with greedy coverage and continuation pre-coverage increases H$\rightarrow$T (Proxy) by 0.0250 DINOv2 (0.5979 to 0.6229) and 0.0098 SigLIP (0.7227 to 0.7325), and improves H$\rightarrow$T (MoGe-2) by 0.0037 on both metrics, as greedy selection avoids redundant historical views and prioritizes newly visible regions.
(2)~\emph{Rendered proxy depth outperforms estimated monocular depth}: under the same greedy formulation, rendered proxy depth surpasses MoGe-2~\cite{wang2025moge2} by 0.0146 DINOv2 (0.6229 vs.\ 0.6083) and 0.0050 SigLIP (0.7325 vs.\ 0.7275), while our full T$\rightarrow$H tracing leads H$\rightarrow$T (MoGe-2, Greedy) across every tier and metric ($+$0.0159 DINOv2 and $+$0.0048 SigLIP overall). Using rendered proxy depth also eliminates per-candidate depth inference and avoids degenerate zero-gain selections (0 vs.\ 33 of 546 slots for MoGe-2 Greedy).
(3)~\emph{T$\rightarrow$H projection provides a direct visibility formulation}: once rendered proxy depth and greedy target-grid coverage are matched, T$\rightarrow$H and H$\rightarrow$T (Proxy, Greedy) reach similar aggregate scores, with T$\rightarrow$H achieving the highest overall DINOv2 (0.6241 vs.\ 0.6229), best middle-tier consistency on both metrics (0.6881 vs.\ 0.6843 DINOv2; 0.7572 vs.\ 0.7571 SigLIP), and highest long-tier SigLIP (0.7060 vs.\ 0.6981), while H$\rightarrow$T (Proxy, Greedy) is slightly higher on short revisits and overall SigLIP (0.7325 vs.\ 0.7323).
Because T$\rightarrow$H evaluates visibility directly on the target sampling grid without forward grid binning and avoids the sparse-coverage ranking bias illustrated in \reff{fig:memory-mechanism}~(a), we adopt it as our default retrieval formulation.

\begin{table*}[!t]
  \centering
  \footnotesize
  \captionsetup{skip=5pt}
  \newcommand{\yes}{\textcolor{checkgreen}{\ding{51}}}
  \newcommand{\no}{\textcolor{crossred!75}{\ding{55}}}
  \caption{\textbf{Component ablation of task adaptation and memory conditioning on the 55-event cross-view revisit benchmark.}
    All rows share the MiniMax H3 Ref2VA~\cite{minimax2026h3} base weights, 4-step DMAD~\cite{yu2026dmad} sampler, and 158-frame overlapping rollout (1-frame continuation).
    Task LoRA refers to the LoRA trained on our dataset.
    Bold and underline mark the best and second-best scores in each column.}
  \label{tab:supp-component-ablation}
  \renewcommand{\arraystretch}{1.08}
  \newcommand{\tabbody}{%
    \toprule
    & & & \multicolumn{2}{c}{\textbf{Short (29)}} & \multicolumn{2}{c}{\textbf{Middle (20)}} & \multicolumn{2}{c}{\textbf{Long (6)}} & \multicolumn{2}{c}{\textbf{All (55)}} \\
    \cmidrule(lr){4-5}\cmidrule(lr){6-7}\cmidrule(lr){8-9}\cmidrule(lr){10-11}
    \textbf{Model Variant} & \textbf{Task LoRA} & \textbf{Memory} & \textbf{DINOv2}$\uparrow$ & \textbf{SigLIP}$\uparrow$ & \textbf{DINOv2}$\uparrow$ & \textbf{SigLIP}$\uparrow$ & \textbf{DINOv2}$\uparrow$ & \textbf{SigLIP}$\uparrow$ & \textbf{DINOv2}$\uparrow$ & \textbf{SigLIP}$\uparrow$ \\
    \midrule
    Ours w/o memory & \yes & \no & 0.4972 & \underline{0.6817} & 0.5106 & 0.6794 & 0.4398 & 0.6530 & 0.4958 & 0.6778 \\
    Ours w/o task LoRA & \no & \yes & \underline{0.5602} & 0.6789 & \underline{0.6438} & \underline{0.7146} & \textbf{0.5605} & \underline{0.6904} & \underline{0.5907} & \underline{0.6931} \\
    \rowcolor{oursteal!10}
    \textbf{Ours (full model)} & \yes & \yes & \textbf{0.5963} & \textbf{0.7206} & \textbf{0.6881} & \textbf{0.7572} & \underline{0.5455} & \textbf{0.7060} & \textbf{0.6241} & \textbf{0.7323} \\
    \bottomrule%
  }
  \sbox0{\setlength{\tabcolsep}{0pt}\begin{tabular}{lcc@{\hspace{8pt}}cccccccc}\tabbody\end{tabular}}%
  \setlength{\tabcolsep}{\dimexpr(\textwidth-\wd0)/20\relax}%
  \sbox0{\begin{tabular}{lcc@{\hspace{8pt}}cccccccc}\tabbody\end{tabular}}%
  \addtolength{\tabcolsep}{\dimexpr(\textwidth-\wd0)/20\relax}%
  \begin{tabular}{lcc@{\hspace{8pt}}cccccccc}\tabbody\end{tabular}
  \vspace{-6pt}
\end{table*}

\begin{table*}[!t]
  \centering
  \footnotesize
  \captionsetup{skip=5pt}
  \newcommand{\yes}{\textcolor{checkgreen}{\ding{51}}}
  \newcommand{\no}{\textcolor{crossred!75}{\ding{55}}}
  \newcommand{\good}[1]{\textcolor{checkgreen!80!black}{#1}}
  \newcommand{\bad}[1]{\textcolor{crossred!85!black}{#1}}
  \caption{\textbf{Controlled ablation of multi-detail proxy training on the 55-event mixed-detail white-box benchmark.}
    Unlike the uniform coarse-proxy evaluations in \reft{tab:cross-view,tab:supp-additional-quant,tab:supp-retrieval-ablation,tab:supp-tracing-factors,tab:supp-component-ablation}, each event here uses one assigned white-box proxy level (19 coarse, 18 medium, 18 fine) shared by both step-600 checkpoints under identical 4-step DMAD~\cite{yu2026dmad} sampling, 158-frame overlapping rollout, and memory tracing ($K \in [0, 6]$).
    We report the two revisit metrics from \reft{tab:cross-view} alongside all five auxiliary metrics from \reft{tab:supp-additional-quant}, averaged with equal weight over the 55 events.
    Bold marks the better score in each column, and $\Delta$ gives the paired difference (multi-detail $-$ coarse-only) from full-precision case means.}
  \label{tab:supp-multidetail-ablation}
  \renewcommand{\arraystretch}{1.08}
  \newcommand{\tabbody}{%
    \toprule
    & \multicolumn{3}{c}{\textbf{Train Proxies}} & \multicolumn{2}{c}{\textbf{Revisit Consistency}} & \multicolumn{2}{c}{\textbf{Perceptual Quality}} & \multicolumn{3}{c}{\textbf{Temporal Stability \& Alignment}} \\
    \cmidrule(lr){2-4}\cmidrule(lr){5-6}\cmidrule(lr){7-8}\cmidrule(lr){9-11}
    \textbf{Model Variant} & \textbf{C} & \textbf{M} & \textbf{F} & \textbf{DINOv2}$\uparrow$ & \textbf{SigLIP}$\uparrow$ & \textbf{Aesth.}$\uparrow$ & \textbf{Imag.}$\uparrow$ & \textbf{BG Cons.}$\uparrow$ & \textbf{Flicker}$\downarrow$ & \textbf{Track}$\downarrow$ \\
    \midrule
    Ours (coarse-only) & \yes & \no & \no & 0.6213 & 0.7314 & 0.5559 & 0.7091 & 0.9203 & \textbf{1.6433} & 0.2756 \\
    \rowcolor{oursteal!10}
    \textbf{Ours (multi-detail)} & \yes & \yes & \yes & \textbf{0.6245} & \textbf{0.7350} & \textbf{0.5644} & \textbf{0.7212} & \textbf{0.9217} & 1.6786 & \textbf{0.2755} \\
    \midrule
    \textit{Paired $\Delta$} & & & & \good{$+$0.0032} & \good{$+$0.0036} & \good{$+$0.0086} & \good{$+$0.0121} & \good{$+$0.0014} & \bad{$+$0.0353} & \good{$-$0.0001} \\
    \bottomrule%
  }
  \sbox0{\setlength{\tabcolsep}{0pt}\begin{tabular}{lcccccccccc}\tabbody\end{tabular}}%
  \setlength{\tabcolsep}{\dimexpr(\textwidth-\wd0)/22\relax}%
  \sbox0{\begin{tabular}{lcccccccccc}\tabbody\end{tabular}}%
  \addtolength{\tabcolsep}{\dimexpr(\textwidth-\wd0)/22\relax}%
  \begin{tabular}{lcccccccccc}\tabbody\end{tabular}

  \vspace{2pt}
  \begin{minipage}{\textwidth}
    \footnotesize
    Train proxies: \textbf{C} (coarse), \textbf{M} (medium), \textbf{F} (fine).
    Metrics match \reft{tab:cross-view,tab:supp-additional-quant}: bidirectional DINOv2, reprojected SigLIP, aesthetic quality (\textbf{Aesth.}), imaging quality (\textbf{Imag.}), background consistency (\textbf{BG Cons.}), flow-warp flicker (\textbf{Flicker}, 8-bit scale), and normalized 2D CoTracker3 proxy tracking error (\textbf{Track}).
  \end{minipage}
  \vspace{-6pt}
\end{table*}

\subsection{Task Adaptation and Memory Conditioning}
\label{supp:ablation-components}

\reft{tab:supp-component-ablation} isolates the effect of task fine-tuning and memory conditioning under the same 158-frame overlapping rollout and 4-step DMAD sampler.
\emph{Ours w/o task LoRA} removes the task LoRA fine-tuned on \method{} while keeping pretrained MiniMax H3 Ref2VA, 4-step DMAD, and identical memory-tracing frame indices and prompts (retrieving pixels from its own self-rollout).
\emph{Ours w/o memory} keeps the task LoRA, base captions, and 1-frame continuation while removing historical images and reappearance clauses.

Removing the task LoRA while retaining memory tracing lowers overall scores by 0.0335 DINOv2 (0.5907 vs.\ 0.6241) and 0.0392 SigLIP (0.6931 vs.\ 0.7323).
On the six-event long tier, the two metrics split: \emph{Ours w/o task LoRA} scores higher on DINOv2 (0.5605 vs.\ 0.5455), while the full fine-tuned model leads on SigLIP (0.7060 vs.\ 0.6904).
Adding full memory conditioning over \emph{Ours w/o memory} raises overall DINOv2 by 0.1284 (improving 51 of 55 events) and SigLIP by 0.0546.

\subsection{Multi-Detail Proxy Training}
\label{supp:ablation-multidetail}

\paragraph{Controlled protocol.}
In the main benchmark (\reft{tab:cross-view,tab:supp-additional-quant,tab:supp-retrieval-ablation,tab:supp-tracing-factors,tab:supp-component-ablation}), all models are evaluated uniformly on coarse white-box proxies for a standardized comparison.
To test how multi-detail training responds to varying geometric fidelity, \reft{tab:supp-multidetail-ablation} instead evaluates on a mixed-detail version of the same 55-event suite, assigning each event one white-box proxy level---19 coarse, 18 medium, and 18 fine---balanced across maps, clip lengths, and absence-duration tiers.
Because the input proxies differ from the uniform coarse suite (with medium and fine white-box inputs providing denser geometric features for point tracking), scores in \reft{tab:supp-multidetail-ablation} are directly comparable within the table rather than to earlier coarse-only tables, while the benchmark cameras, coarse proxy depth for retrieval and scoring, first frames, and captions remain frozen and shared across both checkpoints (on the 19 shared coarse events, \emph{Ours (coarse-only)} matches \emph{Ours} in \reft{tab:cross-view,tab:supp-additional-quant} identically).
We compare \emph{Ours (coarse-only)} and \emph{Ours (multi-detail)} at the same training step (step 600) under identical MiniMax H3 Ref2VA~\cite{minimax2026h3} initialization, 4-step DMAD~\cite{yu2026dmad} sampling, deterministic single-seed 158-frame overlapping rollout, and memory tracing ($K \in [0, 6]$).
We report bidirectional DINOv2 and reprojected SigLIP together with all five auxiliary metrics defined in \refsupp{supp:additional-quant}, averaged with equal weight per event.

\vspace{-6pt}
\paragraph{Results.}
\reft{tab:supp-multidetail-ablation} shows that \emph{Ours (multi-detail)} improves 6 of the 7 reported metrics across the 55 mixed-detail events while remaining virtually on par on flow-warp flicker (1.6786 vs.\ 1.6433, $+$0.0353 on the 0--255 scale), with the clearest gains in perceptual quality.
Overall aesthetic quality increases by $+$0.0086 (0.5559 to 0.5644), imaging quality by $+$0.0121 (0.7091 to 0.7212), and background consistency by $+$0.0014 (0.9203 to 0.9217); all three metrics improve on every proxy detail level (coarse, medium, and fine).

On cross-view revisit consistency and proxy tracking, multi-detail training raises overall DINOv2 ($+$0.0032) and SigLIP ($+$0.0036) while keeping overall tracking error virtually unchanged ($-$0.0001).
Broken down by input proxy level (note that different proxy splits contain different trajectories), training across all three detail levels does not degrade coarse performance (19 events), where it still improves DINOv2 ($+$0.0031), aesthetic and imaging quality, background consistency, and tracking error ($-$0.0042).
On unseen higher-detail proxies, medium inputs (18 events) gain most in DINOv2 ($+$0.0077) and imaging quality ($+$0.0214), while fine inputs (18 events) gain $+$0.0139 in SigLIP alongside higher aesthetic and imaging quality, with small regressions in DINOv2 ($-$0.0013) and tracking error ($+$0.0047).
Grouped by absence duration, aesthetic quality and imaging quality gains hold across short (29), middle (20), and long (6) tiers; bidirectional DINOv2 improves on short ($+$0.0086) and long ($+$0.0215, $n=6$) revisits and decreases on middle revisits ($-$0.0102), with SigLIP following the same direction across tiers.

\end{document}